\documentclass{article} 
\usepackage{iclr2027_conference,times}
\usepackage[normalem]{ulem}

\usepackage{amsmath,amsfonts,bm}

\def\eqref#1{equation~\ref{#1}}

\def\1{\bm{1}}

\DeclareMathAlphabet{\mathsfit}{\encodingdefault}{\sfdefault}{m}{sl}
\SetMathAlphabet{\mathsfit}{bold}{\encodingdefault}{\sfdefault}{bx}{n}

\usepackage{hyperref}
\usepackage{url}
\usepackage{booktabs}
\usepackage{multirow} 
\usepackage{graphicx}
\usepackage{pifont} 
\newcommand{\cmark}{\ding{51}} 
\newcommand{\xmark}{\ding{55}}
\usepackage{wrapfig}
\usepackage{caption}
\title{The Next Step in 3D Generation Post-Training}

\author{Cao Duy \qquad Hong-Phuc Lai \qquad Anh Tran \qquad Phong Nguyen \\ Qualcomm AI Research\thanks{ Qualcomm AI Research is an initiative of Qualcomm Technologies, Inc. } \\ \texttt{\{duycao, phuclai, anhtra, phongnh\}@qti.qualcomm.com} }

\iclrfinalcopy
\begin{document}

\maketitle

\begingroup \renewcommand{\thefootnote}{} \footnotetext{ Project page: \url{https://caoduycp03.github.io/projects/Next3DGen} } \endgroup

\begin{abstract}
Post-training has become an effective approach for aligning generative models with human preferences and task-specific objectives, yet its application to 3D generation remains limited. Existing methods primarily target text-to-3D generation, support only specific model architectures, and rely on insufficiently justified reward and rendering designs, often yielding marginal improvements at substantial training cost. To address these limitations, we introduce \textbf{Next3DGen}, a unified framework that takes the next step in 3D generation post-training by supporting both text-conditioned and image-conditioned generation post-training across single-stage and multi-stage models. We systematically investigate recent efficient RL algorithms and develop a principled reward pipeline based on explicit criteria for 3D generation quality. For image-to-3D generation, Next3DGen applies complementary rewards to the reference-aligned view and its antipodal view, improving unobserved regions while preserving input alignment. For multi-stage generators, we propose tree-structured rollouts that jointly optimize geometry and texture through stage-specific credit assignment. Experiments on text-to-3D and image-to-3D benchmarks show that Next3DGen consistently improves visual quality, condition alignment, and 3D plausibility over pretrained models, substantially outperforms existing post-training methods, while maintaining training efficiency. 
\end{abstract}

\section{Introduction}
\label{intro}
\vspace{-0.1cm}
Recent advances~\citep{xiang2025structured3dlatentsscalable, triposplat} enable high-quality 3D asset creation from text or image, with applications in simulation and extended reality. However, pretrained 3D generators are not explicitly optimized for the qualities required by users and downstream tasks. Since supervised fine-tuning requires costly data and struggles to capture subjective preferences, reward-based post-training offers a promising approach to aligning 3D generators with desired qualities.

Post-training 3D generators, however, poses challenges not addressed by 2D methods~\citep{liu2025flowgrpotrainingflowmatching, zheng2026diffusionnftonlinediffusionreinforcement}, as a 3D asset must be evaluated holistically for semantic alignment, visual quality, and geometric plausibility. These properties are typically assessed by applying reward models to multi-view renderings, making optimization sensitive to reward selection, viewpoint configuration, and reward aggregation. Sparse views may fail to capture informative viewpoints, while naive averaging of rewards across views can encourage ``reward hacking"~\citep{ba2026paretoguidedoptimaltransportmultireward}, such as duplicated or inconsistent structures. Effective 3D post-training therefore requires not only an efficient optimization algorithm, but also a reward pipeline tailored to the properties of 3D generation.

Despite these requirements, existing approaches leave several important gaps. Nabla-R2D3~\citep{liu2025nablar2d3effectiveefficient3d} and AR3D-R1~\citep{tang2025readyrltextto3dgeneration} investigate RL post-training for text-to-3D generation. Although they demonstrate the feasibility of reward-based 3D post-training, both are restricted to text-conditioning and specific model families, excluding image-to-3D generation and modern multi-stage 3D generative models~\citep{xiang2025structured3dlatentsscalable,hunyuan3d2025hunyuan3d21imageshighfidelity}. Their reward pipelines are also either overly simplistic, relying solely on 2D rendering-based rewards, or unnecessarily complex, combining semantically overlapping signals. Consequently, the benefits of complementary reward signals in improving 3D generation remain underexplored.

These limitations raise three fundamental questions. First, how should rewards and viewpoints be designed to improve text-conditioned generation without encouraging view-specific artifacts, while enabling image-conditioned post-training without compromising input alignment? Second, which post-training algorithm delivers strong reward improvements while maintaining high training efficiency for modern 3D generators? Third, how can post-training be extended from a single generator to a multi-stage pipeline with appropriate credit assignment across geometry and texture stages?

To answer these questions, we introduce Next3DGen, a unified RL post-training framework supporting text- and image-conditioned generation across single- and multi-stage architectures. First, we develop simple, principled, and effective reward pipelines tailored to each conditioning setting. For text-to-3D, we evaluate aesthetics, prompt alignment, and semantic plausibility while examining reward models, rendering configurations, reward combinations, and view aggregation. Icosahedron-distributed viewpoints provide broad elevation coverage, while robust multi-view aggregation mitigates Janus-like reward hacking. For image-to-3D, we apply an alignment reward to the reference-aligned view and quality rewards to its antipodal view, separating alignment with the input image from the improvement of unseen regions. Second, we systematically evaluate recent efficient RL algorithms and identify a method that achieves both strong reward improvements and high training efficiency. Finally, we introduce tree-structured rollouts for multi-stage generation, in which each geometry candidate branches into multiple texture variants. Texture rollouts are compared only when they share the same geometry, while each geometry candidate receives aggregated rewards from its texture children, enabling reliable stage-wise credit assignment.

Our contributions are summarized as follows:
\begin{itemize} 
    \item We propose Next3DGen, a unified RL post-training framework that supports both text-to-3D and image-to-3D generation across single- and multi-stage architectures.
    \item We develop an efficient, well-grounded reward pipeline tailored to text-to-3D and image-to-3D generation, with complementary reward and viewpoint designs for each setting.
    \item We present a tree-structured training strategy for multi-stage generators that jointly optimizes geometry and texture models while enabling stage-specific credit assignment.
    \item We systematically evaluate recent efficient RL algorithms for post-training large 3D models. Extensive experiments show that Next3DGen improves overall generation quality over pretrained models and existing post-training frameworks while remaining training-efficient.
\end{itemize}
\section{Related Work}
\label{related_work}
\vspace{-0.1cm}
\paragraph{3D Generative Models.} Early 3D generation methods optimized 3D representations per prompt using 2D rendering losses guided by Score Distillation Sampling (SDS) gradients~\citep{poole2022dreamfusion,wang2023prolificdreamer}, but required costly per-prompt test-time optimization and thus suffered from slow generation. Recent work has shifted toward feed-forward 3D foundation models, progressing from latent diffusion over point clouds and neural fields~\citep{nichol2022point,zeng2022lion} to large-scale 3D DiTs capable of generating fully textured assets~\citep{hunyuan3d2025hunyuan3d21imageshighfidelity,hunyuan3d-2.0,xiang2025nativecompactstructuredlatents}. TRELLIS~\citep{xiang2025structured3dlatentsscalable} separates sparse structure and structured latent generation into two stages, whereas UniLat3D~\citep{wu2025unilat3d} unifies them in a single latent space and flow model. Building on UniLat3D, TIGON~\citep{cen2026textimageconditioned3dgeneration} supports text, image, and joint text-image conditioning through modality-specific backbones and cross-modal fusion. More recently, TripoSplat~\citep{triposplat} introduces adaptive 3D Gaussian representations for image-to-3D generation. Building on these architectural advances, we focus on improving pretrained 3D generators through reward-driven post-training rather than developing a new generative architecture.

\vspace{-0.2cm}

\paragraph{Diffusion Model Post-training.}
Reward-based post-training improves aesthetic quality, prompt alignment, and downstream task performance of diffusion models through gradient-based or RL-based optimization. Gradient-based methods directly differentiate rewards but require differentiable reward models and backpropagation through multi-step sampling trajectories, resulting in substantial memory overhead~\citep{wu2024deep, clark2024directly,liu2025nablagfn}. RL-based methods such as DDPO~\citep{black2024training} formulate reverse diffusion as a Markov Decision Process, with Flow-GRPO~\citep{liu2025flowgrpotrainingflowmatching} extending this formulation to flow-matching models. DiffusionNFT~\citep{ zheng2026diffusionnftonlinediffusionreinforcement} instead incorporates reward signals into the forward flow-matching objective. FDFO~\citep{mcallister2026finitedifferenceflowoptimization} improves sampling efficiency by estimating reward-improving directions from paired rollouts. Nevertheless, the efficacy of these methods for modern large-scale 3D generators remains unclear.

\vspace{-0.2cm}

\paragraph{Post-Training for 3D Generation.} Motivated by the success of diffusion post-training in 2D generation, recent work has extended reward-based alignment to native 3D generators. This extension is particularly important because pretrained 3D generators exhibit conditioning-specific limitations: text-conditioned models capture broad semantics but often suffer from poor visual quality, whereas image-conditioned models preserve visible appearance but may generate implausible unseen regions~\citep{cen2026textimageconditioned3dgeneration}. Specifically, Nabla-R2D3~\citep{liu2025nablar2d3effectiveefficient3d} optimizes 3D diffusion models using 2D rewards within a gradient-based framework, while AR3D-R1~\citep{tang2025readyrltextto3dgeneration} introduces hierarchical GRPO for autoregressive text-to-3D generation. However, both methods are restricted to text-conditioned generation and specific model families: AR3D-R1 targets autoregressive models, whereas Nabla-R2D3 incurs substantial memory overhead on large foundation models and does not readily extend to multi-stage pipelines. Moreover, both yield only modest improvements over their pretrained generators. Our unified framework addresses these limitations by improving text-to-3D quality and alignment while preserving input fidelity and refining unseen regions in image-to-3D generation across single- and multi-stage architectures.

\section{Reward-Based 3D Post-Training}
\label{preliminaries}
\vspace{-0.1cm}

\begin{figure}[t]
\centering 
\includegraphics[width=0.9\linewidth]{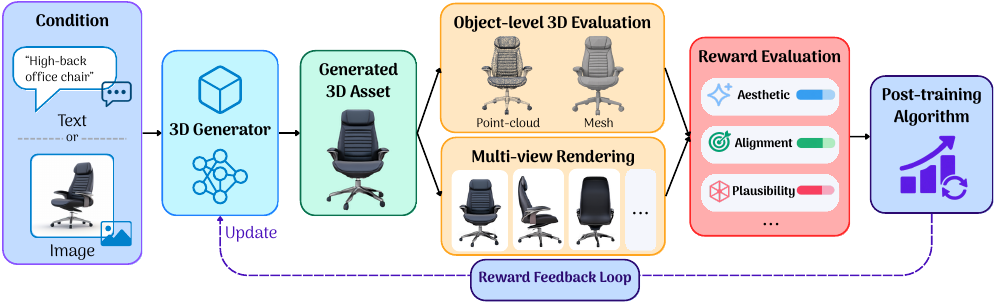}
\vspace{-2mm}
\caption{Overview of reward-based post-training for 3D generation.}
\vspace{-3mm}
\label{fig:overview}
\end{figure}

Reward-based post-training aims to improve a pretrained 3D generator through evaluative feedback. As illustrated in Fig.~\ref{fig:overview}, the generator produces a 3D asset conditioned on text or an image. The asset is evaluated as a complete 3D object and through multi-view renderings to obtain reward signals. These signals guide the post-training algorithm in updating the generator, forming a feedback loop.

Existing methods differ mainly in their reward and rendering designs. Nabla-R2D3~\citep{liu2025nablar2d3effectiveefficient3d} does not systematically define 3D generation quality criteria and post-trains with either aesthetic or normal-consistency rewards. Its four approximately orthogonal views also provide limited elevation coverage and may miss informative viewpoints. It also uses mean aggregation, which may encourage ``reward hacking" and produce visual artifacts. AR3D-R1~\citep{tang2025readyrltextto3dgeneration} defines richer quality criteria but combines several semantically related signals with stage-wise weights, resulting in a complex pipeline that is challenging to transfer across model families. Its reward-model selection and view aggregation are also insufficiently studied, and its six-view configuration may overlook important regions. Moreover, neither method addresses image-conditioned 3D generation.

\section{Reward Design}
\label{reward-design}
\begin{figure}[!t] 
\centering
\includegraphics[width=\linewidth]{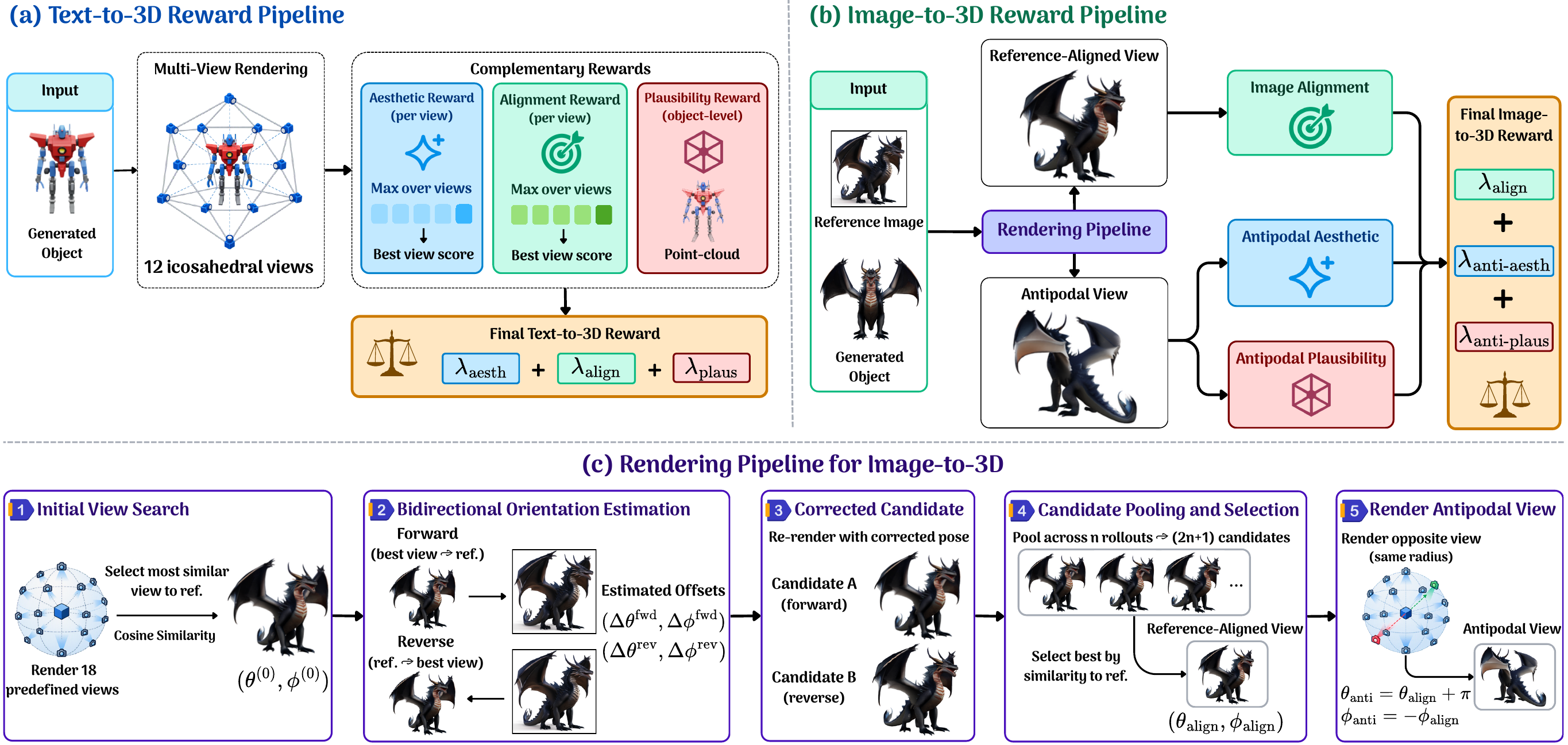}
\vspace{-5mm}
\caption{\textbf{Overview of Next3DGen's reward and rendering pipelines.} (a) Text-to-3D rewards combine multi-view aesthetics and alignment with point-cloud plausibility. (b) Image-to-3D rewards evaluate reference-view alignment and antipodal-view quality using the rendering pipeline in (c). (c) Rendering pipeline for image-to-3D reward evaluation with camera correction.}

\label{fig:reward_pipeline}
\vspace{-3mm}
\end{figure}

\vspace{-0.1cm}
As reward evaluation is central to our 3D post-training framework, we first investigate how rewards and viewpoints should be designed for text- and image-conditioned 3D generation post-training. We then tailor the reward signals, evaluation views, and 3D representations to the requirements of each conditioning setting. Figure~\ref{fig:reward_pipeline} summarizes the reward pipelines of Next3DGen.
\vspace{-0.2cm}

\subsection{Text-to-3D Reward}
\label{text-to-3D-reward}
\vspace{-0.1cm}

For text-to-3D generation, we define three complementary rewards targeting distinct aspects: \emph{Aesthetic}, \emph{Alignment}, and \emph{Plausibility}, which jointly promote visual quality, condition
alignment, and 3D plausibility.

Given $n$ rollouts, let $p_i$, $O_i$, and $\{I_{i,v}\}_{v\in\mathcal{V}}$ denote the prompt, generated object, and rendered images of the $i$-th rollout, respectively, where $i\in\{1,\ldots,n\}$ and $\mathcal{V}$ is the set of viewpoints. We use a 2D preference model to evaluate the Aesthetic Reward for each prompt--image pair $(p_i,I_{i,v})$ and a vision-language model (VLM) to evaluate the Alignment Reward using the prompt: \textit{``Does this image match the caption $p_i$? Answer Yes or No.''}

Different views of a 3D object naturally have different reward upper bounds, as frontal views often contain more distinctive appearance and semantic features than side or back views. Averaging rewards across views may therefore encourage ``reward hacking'' by pressuring the model to improve inherently lower-scoring views~\citep{ba2026paretoguidedoptimaltransportmultireward}. For instance, the model may duplicate these features across views, resulting in ``Janus'' artifacts~\citep{hong2023debiasingscoresprompts2d}. We instead apply max aggregation to Aesthetic and Alignment Rewards, assessing each object through its best-scoring view:
\begin{equation} 
R_i^{\mathrm{aesth}} = \max_{v \in \mathcal{V}} q_{\mathrm{pref}}(p_i, I_{i,v}), \qquad R_i^{\mathrm{text\text{-}align}} = \max_{v \in \mathcal{V}} a_{\mathrm{VLM}}(p_i, I_{i,v}), \end{equation}
where $\mathcal{V}$ denotes the set of camera viewpoints. For the VLM, given the final-token logits $z_Y$ and $z_N$ for \texttt{Yes} and \texttt{No}, respectively, we compute $a_{\mathrm{VLM}} = 100\,\sigma(z_Y-z_N)$.

Since view-based rewards do not assess the complete 3D structure, we complement them with a Plausibility Reward that assesses whether the object is plausible given the text prompt, using a point cloud that represents its global shape and sampled surface colors. Specifically, we employ a 3D multimodal model to evaluate a normalized XYZRGB point cloud $P(O_i)$ containing $8192$ points sampled from the surface of $O_i$, with the prompt: \textit{``Is this object a plausible shape of $p_i$? Answer Yes or No.''} Using the same logit-based scoring function as the VLM, we define: \begin{equation} R_i^{\mathrm{plaus}} = s_{\mathrm{3D-MLLM}}\bigl(p_i,P(O_i)\bigr). \end{equation}
The final text-to-3D reward is the weighted sum:
\begin{equation} 
R_i = \lambda_{\mathrm{aesth}}R_i^{\mathrm{aesth}} + \lambda_{\mathrm{text\text{-}align}}R_i^{\mathrm{text\text{-}align}} + \lambda_{\mathrm{plaus}}R_i^{\mathrm{plaus}}. 
\end{equation}
Unless otherwise specified, we instantiate the 2D preference model, vision-language model and 3D multimodal model with HPSv3~\citep{ma2025hpsv3widespectrumhumanpreference}, Qwen2.5-VL~\citep{bai2025qwen25vltechnicalreport} and PointLLM~\citep{xu2024pointllmempoweringlargelanguage}, respectively.

\subsection{Image-to-3D Reward}
\label{image-to-3D-reward}
\vspace{-0.1cm}
For image-to-3D generation, we prioritize improving alignment with the observed reference view while also ensuring that the unobserved side is visually appealing and semantically plausible. We therefore define three rewards:
\emph{Image Alignment}, \emph{Antipodal Aesthetic}, and
\emph{Antipodal Plausibility}. Image Alignment Reward is applied to the
reference-aligned view, while the antipodal rewards are applied only to its antipodal view. This spatial separation helps prevent preference rewards from compromising alignment with the input image.

Given a reference image $I_i^{\mathrm{ref}}$ and its reference-aligned rendering $I_i^{\mathrm{align}}$, we employ an image encoder to measure image alignment as the cosine similarity between their embeddings. In our implementation, we use DreamSim~\citep{sundaram2024doesperceptualalignmentbenefit} as an image encoder:
 \begin{equation} R_i^{\mathrm{img\text{-}align}} = \left\langle E_{\mathrm{D}}\!\left(I_i^{\mathrm{ref}}\right), E_{\mathrm{D}}\!\left(I_i^{\mathrm{align}}\right) \right\rangle. \end{equation}
For the antipodal view $I_i^{\mathrm{anti}}$, we employ a 2D preference model to evaluate visual quality using the prompt \textit{``Opposite view of a $p_i$''}. Since optimizing aesthetics alone may produce implausible geometry, we complement this reward with a VLM that assesses plausibility from the ordered image pair $(I_i^{\mathrm{ref}},I_i^{\mathrm{anti}})$ using the prompt: \textit{``Image 1 is a reference view of a $p_i$. Image 2 is its candidate antipodal view. Is Image 2 plausible given Image 1? Answer Yes or No.''} We define:
\begin{equation} \begin{aligned} R_i^{\mathrm{anti\text{-}aesth}} &= q_{\mathrm{pref}} \left(p_i, I_i^{\mathrm{anti}} \right), &\qquad R_i^{\mathrm{anti\text{-}plaus}} &= a_{\mathrm{VLM}} \left( p_i, I_i^{\mathrm{ref}}, I_i^{\mathrm{anti}} \right). \end{aligned} \end{equation}
The final image-to-3D reward is a weighted sum, with
weights chosen to prioritize input alignment:
\begin{equation}
R_i
=
\lambda_{\mathrm{img\text{-}align}}R_i^{\mathrm{img\text{-}align}}
+ \lambda_{\mathrm{anti\text{-}aesth}}R_i^{\mathrm{anti\text{-}aesth}}
+ \lambda_{\mathrm{anti\text{-}plaus}}R_i^{\mathrm{anti\text{-}plaus}}.
\end{equation}
Together, these rewards preserve fidelity to the reference view while improving the appearance and plausibility of the unobserved side.

\subsection{Rendering Pipeline}
\label{rendering-setup}
\vspace{-0.1cm}
We render each generated 3D asset from multiple viewpoints for view-based reward evaluation. For text-to-3D generation, we follow the T3Bench
\citep{he2024t3benchbenchmarkingcurrentprogress} camera configuration, placing 12 cameras at the vertices of an icosahedron to provide broad elevation coverage. We fix the camera radius and field of view so that the object remains centered and fully visible.

For image-to-3D generation, our reward design requires identifying the rendered view that best aligns with the reference image, allowing separate rewards to be applied to the reference-aligned and unobserved views. However, modern 3D generative models typically operate in a canonical space in which the reference camera pose is unknown. We therefore search for the reference-aligned view within a fixed object-centered coordinate system, placing cameras on a sphere of radius $r$. For azimuth $\theta$ and elevation $\phi$, the camera center is:
\begin{equation}
(x,y,z)
=
r
\left(
\cos \phi \cos \theta,
\cos \phi \sin \theta,
\sin \phi
\right).
\end{equation}
Because objects in the reference images are predominantly upright, we use a look-at camera with a fixed up direction to constrain the in-plane roll. We then render 18 predefined views, comprising 12 icosahedral and six additional axis-aligned views, and select the view with the highest embedding similarity to the reference image as the initial pose estimate $(\theta_i^{(0)}, \phi_i^{(0)})$.

Although the initial pose $(\theta_i^{(0)},\phi_i^{(0)})$ is close to the reference pose, a residual mismatch may remain. We therefore use OriAny.V2~\citep{wang2026orientv2unifyingorientation} to estimate pose corrections bidirectionally. The forward query treats the selected rendering as the source and the reference image as the target, while the reverse query swaps their roles. We denote the resulting offsets in the common coordinate system by $(\Delta\theta_i^{\mathrm{fwd}},\Delta\phi_i^{\mathrm{fwd}})$ and $(\Delta\theta_i^{\mathrm{rev}},\Delta\phi_i^{\mathrm{rev}})$, respectively. The two corrected pose candidates are:
\begin{align}
(\theta_{i,A}, \phi_{i,A})
&=
(\theta_i^{(0)} + \Delta\theta_i^{\mathrm{fwd}},
\phi_i^{(0)} + \Delta\phi_i^{\mathrm{fwd}}), \\
(\theta_{i,B}, \phi_{i,B})
&=
(\theta_i^{(0)} - \Delta\theta_i^{\mathrm{rev}},
\phi_i^{(0)} - \Delta\phi_i^{\mathrm{rev}}).
\end{align}
For $n$ rollouts, we pool the resulting $2n$ candidates and render
every object from all candidate poses. Let $I_i^{(0)}$ denote the initial
rendering for rollout $i$, and let $I_i^{(k)}$ denote its rendering from the
$k$-th pooled candidate pose, where $k \in \mathcal{C}$ and
$|\mathcal{C}|=2n$. The selected reference-aligned pose is:
\begin{equation} k_i^* = \underset{k\in\{0\}\cup\mathcal{C}}{\arg\max}\; \left\langle E_{\mathrm{D}}\!\left(I_i^{\mathrm{ref}}\right), E_{\mathrm{D}}\!\left(I_i^{(k)}\right) \right\rangle, \qquad (\theta_{\mathrm{align},i},\phi_{\mathrm{align},i}) = (\theta_i^{(k_i^*)},\phi_i^{(k_i^*)}). \end{equation}
Together, bidirectional inference mitigates the estimator's sensitivity to input
order, while shared candidate pooling enables fair comparisons across rollouts
and reduces bias from any individual orientation estimate. At the same radius,
we render its antipodal view as follows:
\begin{equation}
\theta_{\mathrm{anti},i} =
\theta_{\mathrm{align},i} + \pi \pmod{2\pi},
\qquad
\phi_{\mathrm{anti},i} = -\phi_{\mathrm{align},i}.
\end{equation}

\section{Multi-stage Adaptation}
\vspace{-0.1cm}
\begin{wrapfigure}{r}{0.45\columnwidth} 
\vspace{-12mm}
\centering 
\includegraphics[ width=\linewidth ]{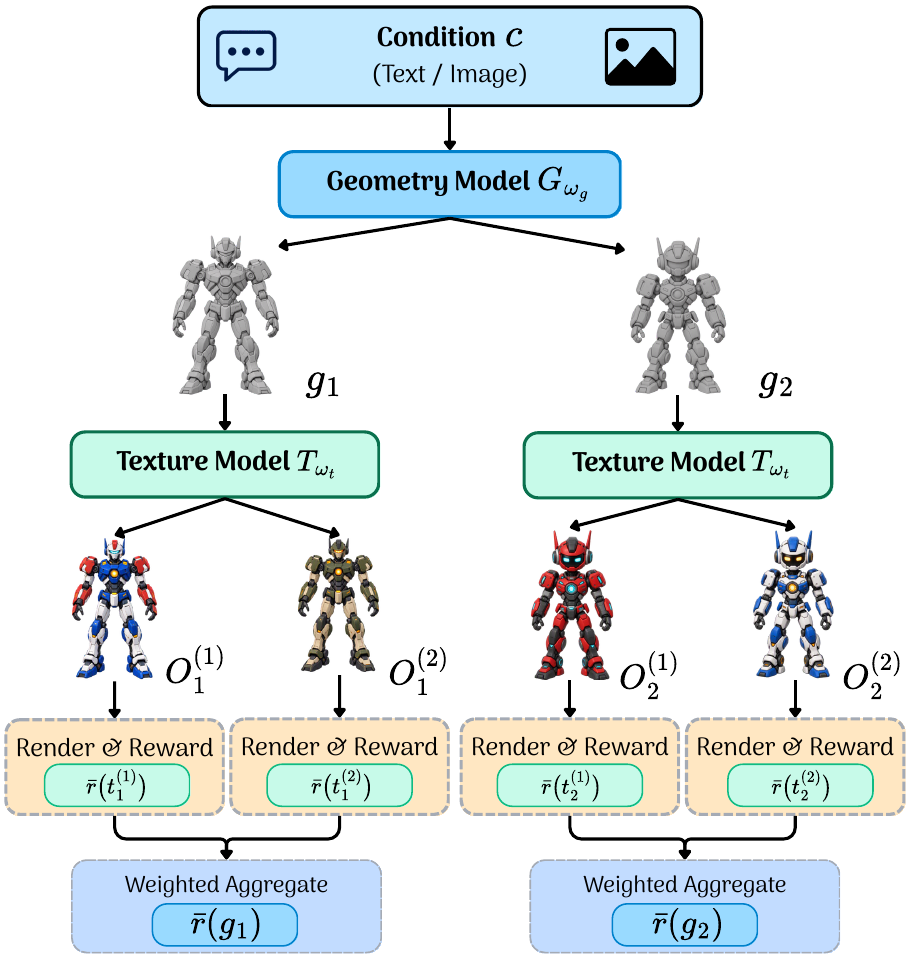} 
\caption{Binary rollouts for a two-stage generator.}
\label{fig:multi-stage-adaptation} 
\vspace{-5mm}
\end{wrapfigure}

Modern 3D generation typically involves multiple interdependent stages, such as geometry synthesis followed by texture generation, while rewards are evaluated only on the final asset, making post-training challenging. A straightforward approach is to post-train one stage while keeping the others frozen, but this produces suboptimal results. Optimizing geometry alone may improve shape quality but cannot address appearance-related requirements, potentially causing the model to exploit the objective through implausible structural changes that compensate for fixed textures, as we show in Sec.~\ref{stage_ablation}. Conversely, optimizing only the texture model produces limited variation because all rollouts share the same geometry, resulting in small reward differences and weak optimization signals. We therefore jointly post-train all stages using a shared rollout tree, with rewards evaluated on the final 3D assets.

\paragraph{Hierarchical rollout construction.} We first consider a two-stage generator comprising a geometry model $G_{\omega_g}$ and a texture model $T_{\omega_t}$. Figure~\ref{fig:multi-stage-adaptation} illustrates its hierarchical rollout tree using groups of size two. Given a condition $c$, the geometry model generates $N_g$ candidate geometries: \begin{equation} g_i \sim G_{\omega_g}(\cdot\mid c), \qquad i\in\{1,\ldots,N_g\}. \label{eq:geometry_rollouts} \end{equation}

For each geometry candidate $g_i$, the texture model generates $N_t$ textured variants: \begin{equation} t_i^{(j)} \sim T_{\omega_t}(\cdot\mid c,g_i), \qquad j\in\{1,\ldots,N_t\}. \label{eq:texture_rollouts} \end{equation} 
The resulting $N_gN_t$ final assets form a hierarchical rollout tree. The first level captures geometry variation, while the second captures texture variation conditioned on each geometry. The final assets and their terminal rewards are defined as: \begin{equation} \begin{aligned} O_i^{(j)} = \bigl(g_i,t_i^{(j)}\bigr), \qquad r_i^{(j)} &= R\bigl(O_i^{(j)},c\bigr). \end{aligned} \label{eq:final_asset_and_reward} \end{equation}

\vspace{-0.2cm}

\paragraph{Stage-wise credit assignment.} Given the hierarchical rollouts above, each texture variant $t_i^{(j)}$ directly inherits the terminal reward of its corresponding final asset: \begin{equation} \bar{r}\bigl(t_i^{(j)}\bigr) = r_i^{(j)}. \label{eq:texture_credit} \end{equation} To assign credit to the preceding geometry stage, we aggregate the rewards of the $N_t$ texture variants generated from each geometry $g_i$:
\vspace{-4mm}
\begin{equation} \bar{r}(g_i) = \sum_{j=1}^{N_t} w_i^{(j)}\bar{r}\bigl(t_i^{(j)}\bigr), \label{eq:geometry_credit} \end{equation} 
where the weights are obtained by normalizing the stored log-probabilities of the texture rollouts: 
\begin{equation} w_i^{(j)} = \frac{ \exp\!\left( \log T_{\omega_{\mathrm{t,old}}} \bigl(t_i^{(j)}\mid c,g_i\bigr) \right) }{ \displaystyle \sum_{j'=1}^{N_t} \exp\!\left( \log T_{\omega_{\mathrm{t,old}}} \bigl(t_i^{(j')}\mid c,g_i\bigr) \right) }, \qquad \sum_{j=1}^{N_t}w_i^{(j)}=1. \label{eq:texture_rollout_weights} \end{equation} 

Importantly, RL optimization compares only sibling rollouts. At the texture stage, variants from different geometries may have mismatched latent shapes and are therefore incompatible for direct comparison under DPO-style objectives. Comparing variants from the same geometry ensures latent shape compatibility and a fair comparison by fixing the condition and all preceding-stage decisions. More generally, terminal rewards are recursively propagated to earlier stages through a normalized, probability-weighted sum over each parent's children. Thus, an $L$-stage generator forms a rollout tree of depth $L$, whose branching factor is determined by the RL algorithm's group size.

\section{Experiments}
\vspace{-0.1cm}
\subsection{Experimental Setup}
\vspace{-0.1cm}
\label{experimental-setup}

\paragraph{Base Models.} For most experiments, we use TIGON~\citep{cen2026textimageconditioned3dgeneration}, a single-stage model supporting both text and image conditioning, to compare RL algorithms and ablate reward designs under the same setup. For multi-stage post-training, we adopt TRELLIS~\citep{xiang2025structured3dlatentsscalable}, a two-stage model supporting both modalities. We further post-train TripoSplat~\citep{triposplat}, a strong image-to-3D model, to assess the generalizability of our method to a more recent architecture.

\vspace{-0.2cm}

\paragraph{Implementation details.} We sample 6,273 Objaverse-XL captions~\citep{deitke2023objaversexluniverse10m3d}, and generate a corresponding image for each using Hunyuan-DiT~\citep{hunyuandit}. For text-to-3D, we evaluate RL algorithms, reward designs, and ablations on 100 post-training prompts, while comparisons with base models and other 3D generators use 100 prompts held out from post-training. For image-to-3D evaluation, we post-train on 5,646 image-caption pairs and reserve the remaining 627 for evaluation. We post-train each model for 100 epochs and report the final-epoch results.

\vspace{-0.2cm}

\paragraph{Text-conditioned Metrics.} For each generated object, we render eight views along a fixed camera orbit centered at the origin. We evaluate each view against the input prompt using CLIP similarity~\citep{clip}, PickScore~\citep{pickscore}, and HPSv3++~\citep{hpsv3++}, and report both the mean and maximum scores across views, while Uni3D~\citep{uni3d} is employed to assess object-level alignment with the text prompt.

\vspace{-0.2cm}

\paragraph{Image-conditioned Metrics.} Following the rendering setup in Sec.~\ref{rendering-setup}, we extract reference-aligned and antipodal views. We measure the CLIP~\citep{clip}, DreamSim~\citep{sundaram2024doesperceptualalignmentbenefit}, and DINOv3~\citep{siméoni2025dinov3} similarities between the reference-aligned view and the input image, and evaluate the antipodal view using HPSv3++~\citep{hpsv3++}. We also measure object-level image alignment with Uni3D~\citep{uni3d}. 

\subsection{Exploration of RL Algorithms}
\label{rl_algorithm_explore}
\vspace{-0.1cm}
We compare four representative post-training algorithms in Tab.~\ref{tab:rl_algorithm_comparison}: Nabla-GFlowNet~\citep{liu2025nablagfn}, DiffusionNFT~\citep{zheng2026diffusionnftonlinediffusionreinforcement}, Flow-GRPO~\citep{liu2025flowgrpotrainingflowmatching}, and FDFO~\citep{mcallister2026finitedifferenceflowoptimization}. We evaluate all four methods on text-to-3D post-training under the same per-epoch sampling budget and train each for 100 epochs.

\begin{table*}[t]
    \centering
    \caption{
        Comparison of RL algorithms for text-conditioned TIGON post-training
        without CFG.
    }
    \label{tab:rl_algorithm_comparison}
    \setlength{\tabcolsep}{3pt}
    \renewcommand{\arraystretch}{0.82}
    \setlength{\aboverulesep}{0.25ex}
    \setlength{\belowrulesep}{0.25ex}

    \begin{tabular}{@{}lccccccc@{}}
        \toprule
        \multirow{2}{*}{Method}
        & \multicolumn{2}{c}{CLIP $\uparrow$}
        & \multicolumn{2}{c}{PickScore $\uparrow$}
        & \multicolumn{2}{c}{HPSv3++ $\uparrow$}
        & \multirow{2}{*}{Uni3D $\uparrow$} \\
        \cmidrule(lr){2-3}
        \cmidrule(lr){4-5}
        \cmidrule(lr){6-7}
        & Max & Mean & Max & Mean & Max & Mean & \\
        \midrule

        Base Model
        & 0.332 & 0.309 & 21.099 & 20.633
        & 0.429 & -0.142 & 0.183 \\
        \midrule

        Nabla-GFlowNet
        & 0.318 & 0.293 & 20.871 & 20.403
        & -0.111 & -0.562 & 0.169 \\

        DiffusionNFT
        & 0.326 & 0.299 & 20.899 & 20.434
        & 0.174 & -0.315 & 0.176 \\

        Flow-GRPO
        & \underline{0.335} & \underline{0.312}
        & \underline{21.363} & \underline{20.890}
        & \underline{1.524} & \underline{0.608}
        & \underline{0.184} \\

        FDFO
        & \textbf{0.342} & \textbf{0.319}
        & \textbf{21.520} & \textbf{21.116}
        & \textbf{3.353} & \textbf{2.133}
        & \textbf{0.193} \\
        \bottomrule
    \end{tabular}
\vspace{-4mm}
\end{table*}

Our results show that FDFO achieves the largest improvement over the pretrained baseline within the same number of training epochs, demonstrating the highest training efficiency. Its group size of two is substantially smaller than the 24--48 samples used by Flow-GRPO and DiffusionNFT, allowing FDFO to cover more prompts and obtain broader training signals under the same per-epoch sampling budget. In contrast, these larger group sizes reduce prompt diversity, while Nabla-GFlowNet is slower and more memory-intensive because each selected denoising timestep requires differentiating the reward through the entire TIGON pipeline, including the flow model, 3D decoder, differentiable rasterizer, and reward models. As FDFO achieves the strongest improvement within the fixed training budget while remaining memory-efficient, we adopt it for all subsequent experiments.

\subsection{Generation Results}
\vspace{-0.1cm}
\begin{figure}[t] 
\centering
\vspace{-0.2cm}
\includegraphics[width=\linewidth]{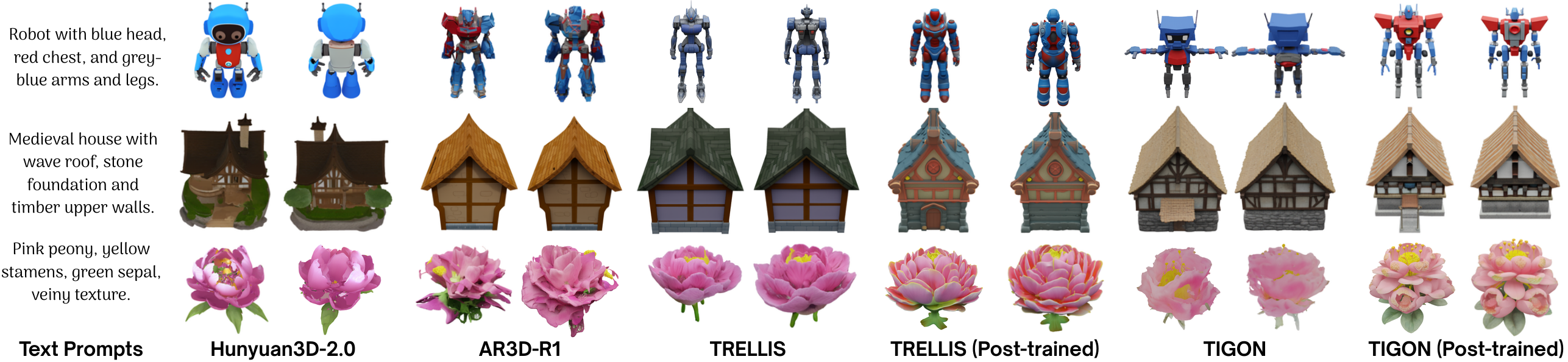}
\vspace{-5mm}
\caption{Qualitative comparison of text-to-3D generation models with CFG.}
\label{fig:text_with_cfg}
\vspace{-3mm}
\end{figure}

\begin{figure}[t] 
\centering 
\includegraphics[width=\linewidth]{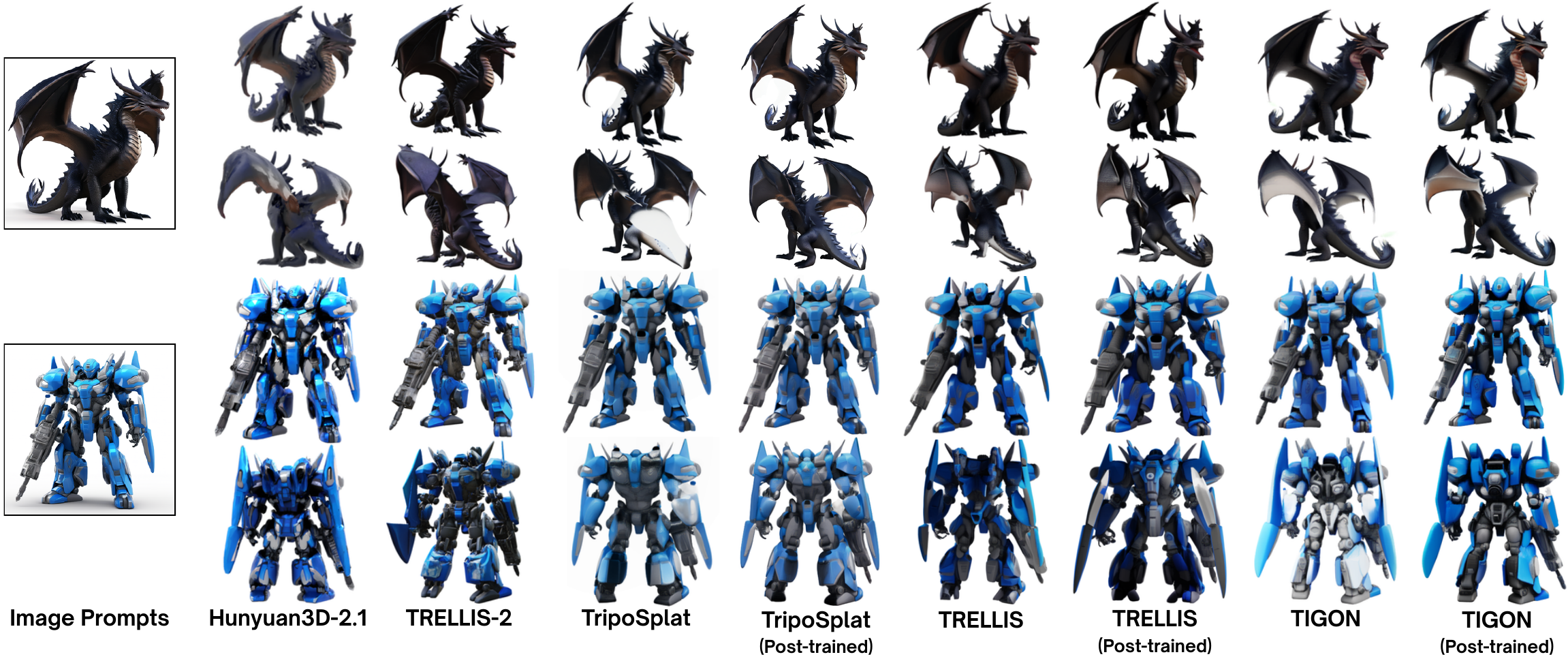}
\vspace{-5mm}
\caption{Comparison of image-to-3D generation models with CFG at $512 \times 512$ resolution.}
\label{fig:image_with_cfg}
\vspace{-5mm}
\end{figure}

\begin{table*}[t] \centering \caption{ Quantitative comparison of text-to-3D generation models with and without CFG. ($^{\dagger}$: requires an additional image-generation model; $^{*}$: post-trained using our framework.) } \label{tab:text_conditioned_comparison} \setlength{\tabcolsep}{3.0pt} \renewcommand{\arraystretch}{0.85} \setlength{\aboverulesep}{0.25ex} \setlength{\belowrulesep}{0.25ex} \begin{tabular}{@{}lcccccccc@{}} \toprule \multirow{2}{*}{Model} & \multirow{2}{*}{CFG} & \multicolumn{2}{c}{CLIP $\uparrow$} & \multicolumn{2}{c}{PickScore $\uparrow$} & \multicolumn{2}{c}{HPSv3++ $\uparrow$} & \multirow{2}{*}{Uni3D $\uparrow$} \\ \cmidrule(lr){3-4} \cmidrule(lr){5-6} \cmidrule(lr){7-8} & & Max & Mean & Max & Mean & Max & Mean & \\ \midrule \multirow{2}{*}{Hunyuan3D-2.0$^\dagger$} & \xmark & 0.322 & 0.283 & 20.713 & 20.043 & -0.042 & -0.693 & 0.173 \\ & \cmark & 0.324 & 0.299 & 20.954 & 20.308 & 0.680 & -0.307 & 0.177 \\ \midrule \multirow{2}{*}{AR3D-R1} & \xmark & 0.265 & 0.235 & 20.105 & 19.653 & -0.905 & -1.048 & 0.141 \\ & \cmark & 0.296 & 0.263 & 20.502 & 20.040 & -0.631 & -0.879 & 0.156 \\ \midrule \multirow{2}{*}{TRELLIS} & \xmark & 0.271 & 0.238 & 20.072 & 19.604 & -0.607 & -0.851 & 0.146 \\ & \cmark & 0.329 & 0.305 & 21.092 & 20.652 & 0.802 & 0.096 & 0.166 \\ \midrule \multirow{2}{*}{TRELLIS$^{*}$} & \xmark & 0.300 & 0.276 & 20.707 & 20.306 & 0.989 & 0.212 & 0.166 \\ & \cmark & \underline{0.333} & \underline{0.310} & 21.145 & 20.734 & 1.297 & 0.480 & 0.171 \\ \midrule \multirow{2}{*}{TIGON} & \xmark & 0.315 & 0.287 & 20.788 & 20.299 & -0.119 & -0.543 & 0.162 \\ & \cmark & 0.332 & 0.306 & 21.165 & 20.658 & 0.581 & -0.118 & 0.177 \\ \midrule \multirow{2}{*}{TIGON$^{*}$} & \xmark & 0.331 & 0.309 & \underline{21.217} & \underline{20.816} & \underline{2.278} & \underline{1.219} & \underline{0.178} \\ & \cmark & \textbf{0.342} & \textbf{0.318} & \textbf{21.379} & \textbf{20.949} & \textbf{2.476} & \textbf{1.400} & \textbf{0.183} \\ \bottomrule \end{tabular} \end{table*}

\begin{table*}[t] \centering \caption{ Quantitative comparison of image-to-3D generation models with and without CFG. ($^{\dagger}$: evaluated using shaded images of PBR meshes; $^{*}$: post-trained using our framework.) } \label{tab:image_conditioned_comparison} \setlength{\tabcolsep}{3pt} \renewcommand{\arraystretch}{0.85} \setlength{\aboverulesep}{0.25ex} \setlength{\belowrulesep}{0.25ex} \begin{tabular}{@{}lcccccc@{}} \toprule Model & CFG & CLIP $\uparrow$ & DreamSim $\uparrow$ & DINOv3 $\uparrow$ & HPSv3++ AV $\uparrow$ & Uni3D $\uparrow$ \\ \midrule \multirow{2}{*}{Hunyuan3D-2.1$^\dagger$} & \xmark & 0.408 & 0.389 & 0.123 & -1.235 & 0.143 \\ & \cmark & 0.830 & 0.805 & 0.801 & 0.775 & 0.230 \\ \midrule \multirow{2}{*}{TRELLIS.2$^\dagger$} & \xmark & 0.797 & 0.774 & 0.728 & 0.873 & 0.234 \\ & \cmark & 0.858 & 0.831 & 0.827 & \underline{1.654} & \textbf{0.295} \\ \midrule \multirow{2}{*}{TRELLIS} & \xmark & 0.865 & 0.855 & 0.858 & 0.884 & 0.250 \\ & \cmark & 0.897 & 0.894 & 0.898 & 1.009 & 0.256 \\ \midrule \multirow{2}{*}{TRELLIS$^{*}$} & \xmark & 0.875 & 0.871 & 0.876 & 1.200 & 0.255 \\ & \cmark & 0.901 & 0.901 & 0.904 & 1.213 & 0.256 \\ \midrule \multirow{2}{*}{TIGON} & \xmark & 0.871 & 0.857 & 0.854 & 0.790 & 0.242 \\ & \cmark & 0.905 & 0.899 & 0.906 & 1.082 & 0.249 \\ \midrule \multirow{2}{*}{TIGON$^{*}$} & \xmark & 0.911 & 0.907 & 0.910 & 1.456 & 0.262 \\ & \cmark & 0.914 & 0.908 & 0.914 & 1.529 & \underline{0.264} \\ \midrule \multirow{2}{*}{TripoSplat} & \xmark & 0.788 & 0.779 & 0.752 & -0.213 & 0.187 \\ & \cmark & \underline{0.919} & \underline{0.923} & 0.925 & 0.843 & 0.224 \\ \midrule \multirow{2}{*}{TripoSplat$^{*}$} & \xmark & 0.917 & \underline{0.923} & \underline{0.926} & 1.398 & 0.225 \\ & \cmark & \textbf{0.929} & \textbf{0.938} & \textbf{0.938} & \textbf{1.667} & 0.234 \\ \bottomrule \end{tabular} 

\end{table*}

\begin{figure}[ht] 
\centering 
\includegraphics[width=\linewidth]{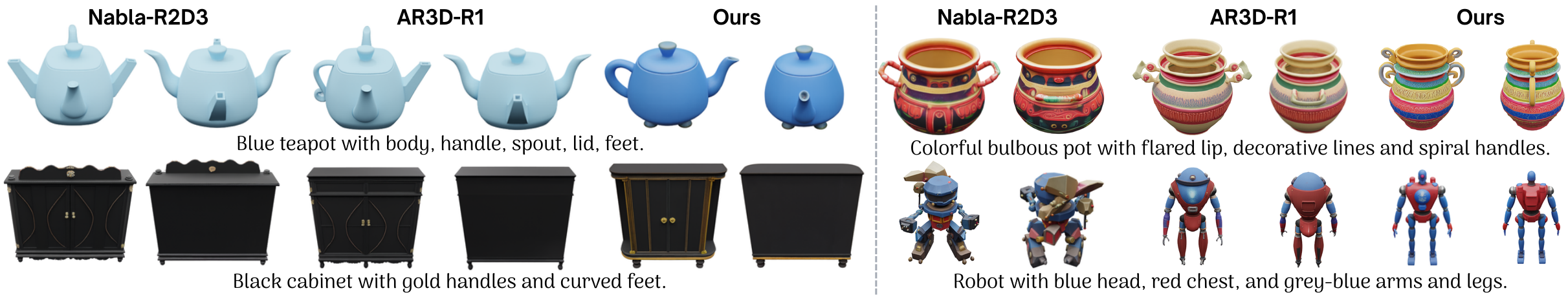}
\vspace{-7mm}
\caption{Comparison of reward pipelines for text-conditioned TIGON post-training without CFG.}
\label{fig:reward_comparison}
\end{figure}

\begin{figure}[!h]
\centering 
\includegraphics[width=\linewidth]{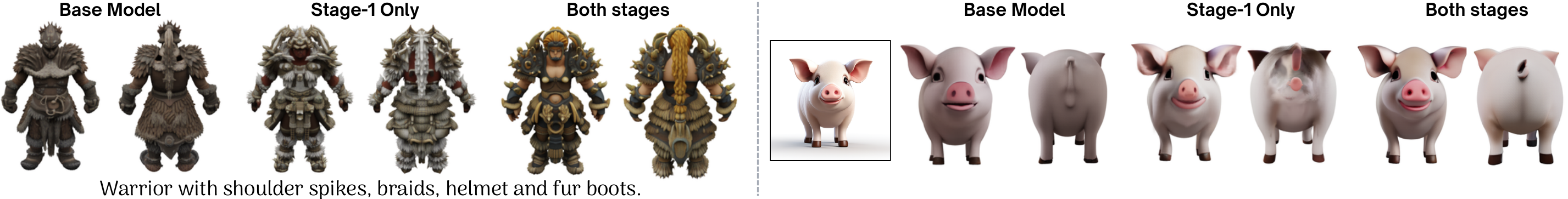}
\vspace{-5mm}
\caption{Stage-1-only vs.\ joint two-stage TRELLIS post-training with CFG.}
\label{fig:stage_ablation}
\end{figure}

\begin{table*}[!h] \centering \caption{ Comparison of reward pipelines for text-conditioned TIGON post-training without CFG. } \label{tab:reward_pipeline_comparison} \setlength{\tabcolsep}{3pt} \renewcommand{\arraystretch}{0.85} \setlength{\aboverulesep}{0.25ex} \setlength{\belowrulesep}{0.25ex} \begin{tabular}{@{}lccccccc@{}} \toprule \multirow{2}{*}{Reward Pipeline} & \multicolumn{2}{c}{CLIP $\uparrow$} & \multicolumn{2}{c}{PickScore $\uparrow$} & \multicolumn{2}{c}{HPSv3++ $\uparrow$} & \multirow{2}{*}{Uni3D $\uparrow$} \\ \cmidrule(lr){2-3} \cmidrule(lr){4-5} \cmidrule(lr){6-7} & Max & Mean & Max & Mean & Max & Mean & \\ \midrule Base Model & 0.332 & 0.309 & 21.099 & 20.633 & 0.429 & -0.142 & 0.183 \\ \midrule Nabla-R2D3 & 0.324 & 0.300 & 21.077 & 20.636 & 0.677 & -0.049 & 0.168 \\ AR3D-R1 & \underline{0.329} & \underline{0.305} & \underline{21.262} & \underline{20.973} & \underline{1.598} & \underline{0.629} & \underline{0.183} \\ Next3DGen (Ours) & \textbf{0.342} & \textbf{0.319} & \textbf{21.520} & \textbf{21.116} & \textbf{3.353} & \textbf{2.133} & \textbf{0.193} \\ \bottomrule 
\vspace{-7mm}
\end{tabular} 

\end{table*}

We compare each post-trained model with its corresponding base model to isolate the improvements introduced by our method, alongside comparisons with existing 3D generation methods. All models are evaluated with and without classifier-free guidance~\citep{ho2022classifierfreediffusionguidance} (CFG). For methods that produce both Gaussian and mesh outputs, we use decoded Gaussians for evaluation.
\vspace{-0.2cm}
\paragraph{Text-Conditioned Generation.}
We compare our post-trained TRELLIS~\citep{xiang2025structured3dlatentsscalable} and TIGON~\citep{cen2026textimageconditioned3dgeneration} models with their pretrained counterparts, as well as Hunyuan3D-2.0~\citep{hunyuan3d-2.0} and AR3D-R1~\citep{tang2025readyrltextto3dgeneration}. Hunyuan3D-2.0 serves as a strong pretrained text-to-3D baseline, while AR3D-R1 represents an existing RL-post-trained model. As shown in Table~\ref{tab:text_conditioned_comparison} and Fig.~\ref{fig:text_with_cfg}, our method consistently improves both visual quality and prompt alignment of the base models, achieving remarkable text-to-3D generation quality.

\vspace{-0.2cm}

\paragraph{Image-Conditioned Generation.}
We evaluate our post-trained TRELLIS~\citep{xiang2025structured3dlatentsscalable}, TIGON~\citep{cen2026textimageconditioned3dgeneration}, and TripoSplat~\citep{triposplat} models against their pretrained counterparts and two strong image-to-3D baselines, Hunyuan3D-2.1~\citep{hunyuan3d2025hunyuan3d21imageshighfidelity} and TRELLIS.2~\citep{xiang2025nativecompactstructuredlatents}. Table~\ref{tab:image_conditioned_comparison} shows that our framework consistently improves the base models, achieving state-of-the-art performance on most metrics. As illustrated in Fig.~\ref{fig:image_with_cfg}, post-training also substantially improves visual quality while remaining competitive with strong existing models.

\vspace{-0.2cm}

\paragraph{Comparison of Reward Designs.} 
We compare our reward design with those adopted by Nabla-R2D3~\citep{liu2025nablar2d3effectiveefficient3d} and AR3D-R1~\citep{tang2025readyrltextto3dgeneration}, using TIGON as the shared base model. To isolate the effect of reward design, all variants use the same FDFO algorithm, training budget, and evaluation protocol without CFG. Table~\ref{tab:reward_pipeline_comparison} and Fig.~\ref{fig:reward_comparison} show that our reward design achieves superior aesthetic quality and condition alignment while avoiding multi-face artifacts, demonstrating greater robustness to reward hacking and yielding more plausible and consistent results.
\vspace{-0.3cm}
\section{Ablation Studies}
\vspace{-0.1cm}
We ablate two key design choices: reward components and multi-stage post-training. All experiments use the training and evaluation data described in Sec.~\ref{experimental-setup}. For the reward ablation, we post-train TIGON~\citep{cen2026textimageconditioned3dgeneration} for 50 epochs and evaluate the final-epoch model without CFG. For the multi-stage ablation, we post-train TRELLIS~\citep{xiang2025structured3dlatentsscalable} for 100 epochs and report the final-epoch results. More ablation studies are provided in Sec.~\ref{more_ablation}.

\subsection{Reward Design Ablation} 
\vspace{-0.1cm}
\begin{table*}[!h] \centering \begin{minipage}[t]{0.49\textwidth} \centering \captionof{table}{Text-conditioned reward ablation. AE, AL, and PL denote Aesthetic, Alignment, and Plausibility Rewards.} \vspace{-2mm} \label{tab:text_reward_ablation} \vspace{2pt} \setlength{\tabcolsep}{4pt} \renewcommand{\arraystretch}{0.9} \resizebox{\linewidth}{!}{ \begin{tabular}{lccc} \toprule Reward & CLIP $\uparrow$ & HPSv3++ $\uparrow$ & Uni3D $\uparrow$ \\ \midrule Base Model & 0.332 & 0.429 & 0.183 \\ \midrule AE & 0.332 & \underline{2.592} & \underline{0.185} \\ AL & \underline{0.345} & 1.577 & \textbf{0.189} \\ PL & 0.334 & 1.411 & 0.179 \\ AE + AL & 0.332 & 2.401 & \underline{0.185} \\ AE + AL + PL & \textbf{0.348} & \textbf{2.645} & \textbf{0.189} \\ \bottomrule \end{tabular} } \end{minipage} \hfill \begin{minipage}[t]{0.49\textwidth} \centering \captionof{table}{ Image-conditioned reward ablation. IA, AA, and AP denote Image Alignment, Antipodal Aesthetic, and Antipodal Plausibility Rewards.} \label{tab:image_reward_ablation} \vspace{-4pt} \setlength{\tabcolsep}{4pt} \renewcommand{\arraystretch}{0.9} \resizebox{\linewidth}{!}{ \begin{tabular}{lccc} \toprule Reward & DINOv3 $\uparrow$ & HPSv3++ AV $\uparrow$ & Uni3D $\uparrow$ \\ \midrule Base Model & 0.854 & 0.790 & 0.242 \\ \midrule IA & 0.901 & 1.224 & 0.255 \\ IA + AA & 0.891 & \underline{1.317} & 0.255 \\ IA + AP & \underline{0.902} & 1.264 & \underline{0.258} \\ IA + AA + AP & \textbf{0.905} & \textbf{1.395} & \textbf{0.259} \\ \bottomrule \end{tabular} } \end{minipage}
\end{table*}
\begin{table*}[!h]
\centering
\footnotesize              
\setlength{\tabcolsep}{3pt} 
\renewcommand{\arraystretch}{0.9} 
\begin{minipage}{0.49\textwidth} \centering \caption{Stage-wise post-training ablation for text-conditioned TRELLIS without CFG.} \vspace{-2mm} \label{tab:text_joint_posttraining_ablation} \setlength{\tabcolsep}{5pt} \renewcommand{\arraystretch}{0.9} \resizebox{\linewidth}{!}{ \begin{tabular}{lccc} \toprule Training Stage & CLIP $\uparrow$ & HPSv3++ $\uparrow$ & Uni3D $\uparrow$ \\ \midrule Base Model & 0.298 & -0.203 & 0.164 \\ \midrule Stage 1 Only & 0.310 & 0.690 & 0.171 \\ Both stages & \textbf{0.322} & \textbf{1.753} & \textbf{0.182} \\ \bottomrule \end{tabular} } \end{minipage} \hfill \begin{minipage}{0.49\textwidth} \centering \caption{Stage-wise post-training ablation for image-conditioned TRELLIS without CFG.} \label{tab:image_joint_posttraining_ablation} \setlength{\tabcolsep}{5pt} \renewcommand{\arraystretch}{0.9} \resizebox{\linewidth}{!}{ \begin{tabular}{lccc} \toprule Training Stage & DINOv3 $\uparrow$ & HPSv3++ AV $\uparrow$ & Uni3D $\uparrow$ \\ \midrule Base Model & 0.858 & 0.884 & 0.250 \\ \midrule Stage 1 Only & 0.865 & 1.096 & 0.252 \\ Both stages & \textbf{0.876} & \textbf{1.200} & \textbf{0.255} \\ \bottomrule \end{tabular} } \end{minipage}
\end{table*}

\paragraph{Text-Conditioned Rewards.} 
In Sec.~\ref{text-to-3D-reward}, we design three rewards that intuitively target distinct aspects of 3D generation quality. To verify this, we evaluate them individually and in combination. Table~\ref{tab:text_reward_ablation} shows that these rewards complement one another in improving generation quality. Aesthetic Reward primarily improves visual metrics, whereas Alignment Reward improves alignment-related metrics. Although Plausibility Reward provides limited improvements on its own, combining it with the other two rewards enables the model to achieve the best performance across all metrics, outperforming their combination without it.

\vspace{-0.2cm}

\paragraph{Image-Conditioned Rewards.} 
In Sec.~\ref{image-to-3D-reward}, we prioritize alignment with the input image while ensuring that unseen views remain visually appealing and semantically plausible. We therefore evaluate the Image Alignment Reward alone and in combination with either or both the Antipodal Aesthetic and Antipodal Plausibility Rewards. Table~\ref{tab:image_reward_ablation} shows that the Image Alignment Reward accounts for most of the improvement over the base model, while combining all three rewards achieves the best performance across all metrics, confirming their complementary effects.
\vspace{-2mm}
\subsection{Individual-Stage vs.\ Joint Post-Training}
\label{stage_ablation}
We compare post-training only the first stage with jointly post-training both stages. We omit second-stage-only results because fixed geometry yields insufficient rollout variation and weak signals for effective optimization. As shown in Tables~\ref{tab:text_joint_posttraining_ablation} and~\ref{tab:image_joint_posttraining_ablation} and Fig.~\ref{fig:stage_ablation}, first-stage-only post-training improves the base model but can introduce implausible structural changes to compensate for the fixed subsequent stage. In contrast, joint post-training enables coordinated refinement across stages, yielding more plausible results and consistently better performance across all metrics.
\vspace{-2mm}
\section{Conclusion}
\vspace{-0.2cm}
We introduced Next3DGen, a unified framework for reward-based post-training of text- and image-conditioned 3D generators across single- and multi-stage architectures. Next3DGen combines conditioning-specific reward and rendering pipelines with an efficient post-training algorithm to improve aesthetic quality, condition alignment, and 3D plausibility. For multi-stage generators, our tree-structured rollouts enable joint optimization with stage-specific credit assignment. Extensive experiments across multiple architectures demonstrate consistent improvements over pretrained models and existing post-training approaches. We hope Next3DGen provides a general foundation for aligning future 3D generative models with diverse user preferences and task-specific objectives.

\newpage
\subsection*{AI use statement}

In this work, we used generative AI tools to polish author-written text, create small visual elements for figures, and assist with portions of code development. All manuscript content was written before language polishing, and all AI-assisted text, visualizations, and code were reviewed, edited, and verified by the authors. We did not use generative AI for research ideation, literature review, experimental design, data analysis, or drawing scientific conclusions; these tasks were performed by the authors. We take full responsibility for the final content of this work, including all text, claims, code, and visual artifacts produced with the assistance of generative AI.

\bibliography{iclr2027_conference}
\bibliographystyle{iclr2027_conference}

\newpage
\appendix
\section{Preliminaries}
\vspace{-1mm}
\paragraph{RL Post-Training Algorithms.} Let $c$ denote a prompt and $x_0 \sim p_\omega(x_0 \mid c)$ be the final denoised latent generated by the diffusion model parameterized by $\omega$. This latent is mapped to the final output $y$ via a decoder $D$, such that $y = D(x_0)$. Given a (potentially black-box) reward function $\mathcal{R}$, the post-training objective is to maximize the expected reward:
\begin{equation}
\max_{\omega} \mathbb{E}_{c, x_0 \sim p_\omega(x_0\mid c)} \big[ \mathcal{R}(D(x_0), c) \big].
\end{equation}

\textbf{FDFO}~\citep{mcallister2026finitedifferenceflowoptimization} compares paired rollouts indexed by $b \in \{1,2\}$.
Given their terminal outputs $y^{(1)}$ and $y^{(2)}$, we define the signed reward difference $\Delta\mathcal{R} =\mathcal{R}(y^{(2)},c)-\mathcal{R}(y^{(1)},c)$ and normalized latent displacement $\overline{\Delta x} = (x_0^{(2)}-x_0^{(1)})/(\|x_0^{(2)}-x_0^{(1)}\|_{\mathrm{RMS}}^2+\varepsilon)$.
FDFO propagates this terminal preference to cached denoising timesteps $t_k$ by constructing a target velocity $v_{\mathrm{target},k}^{(b)}= v_{\mathrm{ref},k}^{(b)}-\overline{\Delta x}$ for both branches, where $v_{\mathrm{ref},k}^{(b)}$ is the rollout model's velocity.
The model $v_{\omega,k}^{(b)}$ is updated using an SPO-based objective with a proxy ratio $\rho_\omega^{(b,k)}$:
\begin{align}
    \rho_\omega^{(b,k)}&= \exp\left(\left\|v_{\mathrm{target},k}^{(b)}-v_{\mathrm{ref},k}^{(b)}\right\|_2^2-\left\|v_{\mathrm{target},k}^{(b)}-v_{\omega,k}^{(b)}\right\|_2^2\right),\\
    \mathcal{L}_{\mathrm{FDFO}}(\omega)&= -\Delta\mathcal{R}\,\rho_\omega^{(b,k)}-\frac{|\Delta\mathcal{R}|}{2\epsilon_{\mathrm{SPO}}}\left(\rho_\omega^{(b,k)}-1\right)^2,
\end{align}
where $\epsilon_{\mathrm{SPO}}>0$ controls the strength of the trust-region regularization.

Alternatively, to apply policy gradient methods like \textbf{Flow-GRPO}~\citep{liu2025flowgrpotrainingflowmatching}, the reverse process must be framed as a stochastic Markov Decision Process (MDP). Flow-GRPO injects stochasticity into the deterministic flow via an SDE under velocity parameterization $v_\omega$:
\begin{equation}
    dx_t = \underbrace{\left[ v_\omega(x_t, t) + \frac{g_t^2}{2t} \big( x_t + (1 - t)v_\omega(x_t, t) \big) \right]}_{f_\omega(x_t, t)} dt + g_t dw_t,
\end{equation}
where $g_t = a\sqrt{t(1-t)}$ controls the injected noise. Euler--Maruyama discretization with a positive backward step size $\Delta t$ yields likelihood-tractable Gaussian transition kernels:
\begin{equation}
    \pi_\omega(x_{t-\Delta t} \mid x_t) =\mathcal{N}\Big(x_t - f_\omega(x_t,t)\Delta t,\,g_t^2 \Delta t I\Big),
\end{equation}
which enables direct step-by-step optimization using standard policy gradients.

\section{More Implementation Details}
\vspace{-0.1cm}
\subsection{Training Details}
\vspace{-0.1cm}
We provide additional implementation details for each base model, including model-specific sampling configurations, optimization hyperparameters, FDFO hyperparameters, and reward weights.

\vspace{-0.2cm}

\paragraph{Model Configuration.} We apply LoRA~\citep{hu2021loralowrankadaptationlarge} to all linear layers of TIGON~\citep{cen2026textimageconditioned3dgeneration}, TRELLIS~\citep{xiang2025structured3dlatentsscalable}, and TripoSplat~\citep{triposplat}, using rank 16, scaling factor 32, zero dropout, and bf16 precision. TIGON uses 35 sampling steps with a churn weight of 0.0025. TRELLIS uses 25 sampling steps per stage, for a total of 50 steps, with a churn weight of 0.004, while TripoSplat uses 20 sampling steps with a churn weight of 0.005. All models are trained with a CFG~\citep{ho2022classifierfreediffusionguidance} scale of 1.0 and a KL-divergence weight of 0.04. 

\vspace{-0.2cm}

\paragraph{Optimization.} We use the Adam optimizer~\citep{kingma2017adammethodstochasticoptimization} with a learning rate of $1\times10^{-4}$, $\beta_1=0.9$, $\beta_2=0.999$, weight decay of $1\times10^{-4}$, and $\epsilon_{\mathrm{Adam}}=1\times10^{-8}$. We set the SPO clipping parameter $\epsilon_{\mathrm{SPO}}=0.03$ and clip the gradient norm to 1.0. Each epoch contains 128 rollout pairs and 4 gradient-update steps.

\vspace{-0.2cm}

\paragraph{Rendering Configuration.} For reward evaluation, we render each view at a resolution of $512\times512$ using a camera radius of 2 and a field of view of $40^\circ$. 

\vspace{-0.2cm}

\paragraph{Reward Weights.} We select reward weights based on the scales of reward differences produced by the corresponding reward models. For text-to-3D post-training, we use: \[ \lambda_{\mathrm{aesth}}=1.0,\qquad \lambda_{\mathrm{text\text{-}align}}=0.1,\qquad \lambda_{\mathrm{plaus}}=0.1. \] For image-to-3D post-training, we assign a larger weight to the Image Alignment Reward to prioritize fidelity to the input image, while accounting for differences in reward-difference scales: \[ \lambda_{\mathrm{img\text{-}align}}=10.0,\qquad \lambda_{\mathrm{anti\text{-}aesth}}=0.05,\qquad \lambda_{\mathrm{anti\text{-}plaus}}=0.005. \]
\subsection{Computational Cost}
\vspace{-0.1cm}
\paragraph{FDFO Training Cost.}
For all models, we adjust the per-GPU batch size to maintain approximately 60--70\,GB of VRAM usage, resulting in a batch size of 2 per GPU. We train each model for 100 epochs on 8 NVIDIA A100 80\,GB GPUs, requiring approximately 2 days for TripoSplat, 3 days for TIGON, and 4 days for TRELLIS. The difference in training time primarily arises from the number of sampling steps required by each model. 

\vspace{-0.2cm}

\paragraph{RL Baseline Training Cost.}
In Sec.~\ref{rl_algorithm_explore}, we train TIGON with Flow-GRPO~\citep{liu2025flowgrpotrainingflowmatching} and DiffusionNFT~\citep{zheng2026diffusionnftonlinediffusionreinforcement} using a group size of 32 and 8 prompts per epoch, yielding 256 samples per epoch to match the sampling budget of FDFO~\citep{mcallister2026finitedifferenceflowoptimization}. Both methods use a batch size of 2 per GPU and require approximately 3 days for 100 epochs. Under the same sampling budget and batch size, training with Nabla-GFlowNet~\citep{liu2025nablagfn} requires approximately 6 days for 100 epochs.

\section{More Experiment Details}
\vspace{-0.1cm}
We provide additional experimental details, including the rendering protocols for text-to-3D and image-to-3D evaluation, Uni3D inference procedure, and inference configurations of each baseline.
\subsection{Evaluation Protocol}
\vspace{-0.1cm}
\paragraph{Text-to-3D Evaluation.} As described in Sec.~\ref{experimental-setup}, we render eight views with yaw angles uniformly spaced at $45^\circ$. We use a fixed pitch of $30^\circ$, a camera radius of $2$, a field of view of $40^\circ$, and a resolution of $512\times512$. 
\vspace{-0.2cm}
\paragraph{Image-to-3D Evaluation.} We follow the rendering pipeline described in Sec.~\ref{rendering-setup}, using a camera radius of $2$, a field of view of $40^\circ$, and a resolution of $512\times512$. 
\vspace{-0.2cm}
\paragraph{Uni3D Evaluation.} To compute the Uni3D score~\citep{uni3d}, we uniformly sample 10,000 points from each generated 3D asset, encode the resulting point cloud, and compare its representation with the corresponding text or image CLIP embedding~\citep{clip}.

\subsection{Baseline Configurations}
\vspace{-0.1cm}
We evaluate each baseline using its default inference configuration. For evaluations without classifier-free guidance (CFG), we set the guidance scales of all modules within each 3D generator to $1.0$, while leaving those of external modules, such as text-to-image models and texture-baking modules, unchanged.
\vspace{-0.2cm}
\paragraph{Text-to-3D Baselines.} For Hunyuan3D-2.0~\citep{hunyuan3d-2.0}, we run Hunyuan-DiT~\citep{hunyuandit} for text-to-image generation using 25 steps and a CFG scale of $5.0$. Shape generation uses 50 steps with a CFG scale of $5.0$. Texture generation uses 50 delight steps with a CFG scale of $1.5$, followed by 30 multiview painting steps with a guidance scale of $2.0$. For AR3D-R1~\citep{tang2025readyrltextto3dgeneration} and TRELLIS~\citep{xiang2025structured3dlatentsscalable}, both generation stages use 25 steps with a CFG scale of $7.5$. TIGON uses 35 steps with a CFG scale of $3.0$. 
\vspace{-0.2cm} 
\paragraph{Image-to-3D Baselines.} Hunyuan3D-2.1~\citep{hunyuan3d2025hunyuan3d21imageshighfidelity} uses 50 diffusion steps with a CFG scale of $5.0$ for shape generation. For texture generation, its multiview diffusion stage uses 15 steps with a CFG scale of $3.0$. TRELLIS.2~\citep{xiang2025nativecompactstructuredlatents} uses 12 steps for each of its sparse-structure, shape-SLat, and texture-SLat stages, with guidance scales of $7.5$, $7.5$, and $1.0$, respectively. For TRELLIS~\citep{xiang2025structured3dlatentsscalable}, both generation stages use 25 steps with a CFG scale of $5.0$. TIGON uses 35 steps with a CFG scale of $3.0$, while TripoSplat~\citep{triposplat} uses 20 steps with a CFG scale of $3.0$.

\section{More Experiments}
\vspace{-0.1cm}
\subsection{Text-to-3D Evaluation on Post-Training Prompts}
\label{app:seen_prompts}
\begin{table*}[t] \centering \caption{Quantitative comparison of text-to-3D generation models with and without CFG on samples seen during post-training. ($^{\dagger}$: requires an additional image-generation model; $^{*}$: post-trained using our framework.)} 
\label{tab:text_conditioned_comparison_trainset} 
\setlength{\tabcolsep}{3.5pt} \renewcommand{\arraystretch}{0.85} \resizebox{\textwidth}{!}{ \begin{tabular*}{\textwidth}{ @{\extracolsep{\fill}}lcccccccc } \toprule \multirow{2}{*}{Model} & \multirow{2}{*}{CFG} & \multicolumn{2}{c}{CLIP $\uparrow$} & \multicolumn{2}{c}{PickScore $\uparrow$} & \multicolumn{2}{c}{HPSv3++ $\uparrow$} & \multirow{2}{*}{Uni3D $\uparrow$} \\ \cmidrule(lr){3-4} \cmidrule(lr){5-6} \cmidrule(lr){7-8} & & Max & Mean & Max & Mean & Max & Mean & \\ \midrule 
\multirow{2}{*}{Hunyuan3D-2.0$^\dagger$} & \xmark & 0.323 & 0.289 & 21.017 & 20.345 & 0.409 & -0.474 & 0.175 \\ & \cmark & 0.329 & 0.299 & 21.209 & 20.614 & 1.113 & -0.044 & 0.182 \\ \midrule 
\multirow{2}{*}{AR3D-R1} & \xmark & 0.288 & 0.259 & 20.583 & 20.117 & -0.414 & -0.763 & 0.158 \\ & \cmark & 0.317 & 0.288 & 20.940 & 20.488 & -0.070 & -0.521 & 0.172 \\ \midrule 
\multirow{2}{*}{TRELLIS} & \xmark & 0.298 & 0.271 & 20.637 & 20.181 & -0.203 & -0.654 & 0.164 \\ & \cmark & 0.338 & 0.315 & 21.472 & 21.074 & 1.307 & 0.437 & 0.181 \\ \midrule 
\multirow{2}{*}{TRELLIS$^{*}$} & \xmark & 0.322 & 0.300 & 21.119 & 20.703 & 1.753 & 0.808 & 0.182 \\ & \cmark & \underline{0.344} & \underline{0.321} & 21.501 & 21.103 & 1.950 & 0.971 & 0.185 \\ \midrule 
\multirow{2}{*}{TIGON} & \xmark & 0.332 & 0.309 & 21.099 & 20.633 & 0.429 & -0.142 & 0.183 \\ & \cmark & 0.343 & 0.319 & 21.391 & 20.912 & 1.217 & 0.341 & 0.186 \\ \midrule 
\multirow{2}{*}{TIGON$^{*}$} & \xmark & 0.342 & 0.319 & \underline{21.520} & \underline{21.116} & \underline{3.353} & \textbf{2.133} & \underline{0.193} \\ & \cmark & \textbf{0.348} & \textbf{0.326} & \textbf{21.619} & \textbf{21.217} & \textbf{3.386} & \underline{2.129} & \textbf{0.195} \\ \bottomrule 
\end{tabular*}}
\end{table*}

Because the evaluation prompts in Tab.~\ref{tab:text_conditioned_comparison} were held out from post-training, we additionally evaluate on prompts used during post-training to assess our framework's ability to optimize 3D generators toward targeted objectives. As shown in Tab.~\ref{tab:text_conditioned_comparison_trainset}, post-training consistently improves all evaluated metrics across both TRELLIS and TIGON. These improvements across both seen and held-out prompts demonstrate that our framework effectively steers 3D generators toward these objectives while generalizing beyond the post-training prompts.

\subsection{Text-to-3D Evaluation on Out-of-Distribution Prompts}
\label{app:t3bench}
\begin{table*}[t]
\centering
\caption{Quantitative comparison of pretrained and post-trained text-conditioned TIGON without CFG on 1,000 T3Bench-style prompts.
($^{*}$: post-trained using our framework.)}
\label{tab:t3bench}
\setlength{\tabcolsep}{3.5pt}
\renewcommand{\arraystretch}{0.85}
\resizebox{\textwidth}{!}{%
\begin{tabular*}{\textwidth}{@{\extracolsep{\fill}}lccccccc}
\toprule
\multirow{2}{*}{Model}
& \multicolumn{2}{c}{CLIP $\uparrow$}
& \multicolumn{2}{c}{PickScore $\uparrow$}
& \multicolumn{2}{c}{HPSv3++ $\uparrow$}
& \multirow{2}{*}{Uni3D $\uparrow$} \\
\cmidrule(lr){2-3}\cmidrule(lr){4-5}\cmidrule(lr){6-7}
& Max & Mean & Max & Mean & Max & Mean & \\
\midrule
TIGON
& 0.286 & 0.259 & 20.609 & 20.093 & 0.445 & $-0.191$ & 0.171 \\
\midrule
TIGON$^{*}$
& \textbf{0.323} & \textbf{0.304}
& \textbf{21.125} & \textbf{20.711}
& \textbf{2.164} & \textbf{1.156} & \textbf{0.185} \\
\bottomrule
\end{tabular*}%
}
\end{table*}
We evaluate pretrained and post-trained TIGON on 1,000 T3Bench-style prompts without classifier-free guidance (CFG) to examine the generalization of post-training gains to a different prompt distribution. We use 100 single-object prompts from T3Bench~\citep{he2024t3benchbenchmarkingcurrentprogress} as examples to generate 900 additional prompts in the same style with GPT-6 Astra~\citep{openai2026gpt6astra}. The resulting set contains more diverse and compositional descriptions than the Objaverse captions used for post-training. Using the same metrics as in our main text-to-3D evaluation, Tab.~\ref{tab:t3bench} shows that post-trained TIGON outperforms its pretrained counterpart across all reported metrics. These results suggest that reward-based post-training can improve the general generation capabilities of pretrained 3D models, even with a relatively small post-training dataset.

\subsection{Human Preference Study}
\label{app:user_study}
We conduct a human preference study to evaluate the impact of post-training on perceived 3D generation quality. The study covers TIGON and TRELLIS for text-to-3D, and TIGON, TRELLIS, and TripoSplat for image-to-3D, including examples generated with and without CFG. For each comparison, participants are presented with an input text or image and two randomly ordered $360^\circ$ rendering videos, corresponding to the pretrained and post-trained outputs. Participants independently select the better output for each of three criteria: Input Alignment, which measures how closely the object matches the input; Visual Appeal, which evaluates its aesthetic quality; and Object Plausibility, which assesses its coherence, semantic plausibility, and visible artifacts across views. The study involves 281 participants, each completing 16 comparisons per conditioning type, yielding 4,496 comparisons per criterion in each setting.

\begin{table*}[t]
\centering
\caption{Human preference study results for text-to-3D generation.}
\label{tab:user_study_text}
\setlength{\tabcolsep}{3.5pt}
\renewcommand{\arraystretch}{0.85}
\resizebox{\textwidth}{!}{%
\begin{tabular*}{\textwidth}{@{\extracolsep{\fill}}lcccc}
\toprule
\multirow{2}{*}{Criterion}
& \multicolumn{2}{c}{TRELLIS}
& \multicolumn{2}{c}{TIGON} \\
\cmidrule(lr){2-3}
\cmidrule(lr){4-5}
& Base & Post-trained & Base & Post-trained \\
\midrule
\textit{Input Alignment} & & & & \\
$^\uparrow$Selections
& 585 & \textbf{1663} & 473 & \textbf{1775} \\
$^\uparrow$Percentage$_\%$
& 26.02 & \textbf{73.98} & 21.04 & \textbf{78.96} \\
\midrule
\textit{Visual Appeal} & & & & \\
$^\uparrow$Selections
& 352 & \textbf{1896} & 460 & \textbf{1788} \\
$^\uparrow$Percentage$_\%$
& 15.66 & \textbf{84.34} & 20.46 & \textbf{79.54} \\
\midrule
\textit{Object Plausibility} & & & & \\
$^\uparrow$Selections
& 505 & \textbf{1743} & 397 & \textbf{1851} \\
$^\uparrow$Percentage$_\%$
& 22.46 & \textbf{77.54} & 17.66 & \textbf{82.34} \\
\bottomrule
\end{tabular*}%
}
\end{table*}

\begin{table*}[t]
\centering
\caption{Human preference study results for image-to-3D generation.}
\label{tab:user_study_image}
\setlength{\tabcolsep}{3.5pt}
\renewcommand{\arraystretch}{0.85}
\resizebox{\textwidth}{!}{%
\begin{tabular*}{\textwidth}{@{\extracolsep{\fill}}lcccccc}
\toprule
\multirow{2}{*}{Criterion}
& \multicolumn{2}{c}{TRELLIS}
& \multicolumn{2}{c}{TIGON}
& \multicolumn{2}{c}{TripoSplat} \\
\cmidrule(lr){2-3}
\cmidrule(lr){4-5}
\cmidrule(lr){6-7}
& Base & Post-trained
& Base & Post-trained
& Base & Post-trained \\
\midrule
\textit{Input Alignment} & & & & & & \\
$^\uparrow$Selections
& 317 & \textbf{1088} & 246 & \textbf{1159} & 327 & \textbf{1359} \\
$^\uparrow$Percentage$_\%$
& 22.56 & \textbf{77.44} & 17.51 & \textbf{82.49} & 19.40 & \textbf{80.60} \\
\midrule
\textit{Visual Appeal} & & & & & & \\
$^\uparrow$Selections
& 264 & \textbf{1141} & 311 & \textbf{1094} & 328 & \textbf{1358} \\
$^\uparrow$Percentage$_\%$
& 18.79 & \textbf{81.21} & 22.14 & \textbf{77.86} & 19.45 & \textbf{80.55} \\
\midrule
\textit{Object Plausibility} & & & & & & \\
$^\uparrow$Selections
& 292 & \textbf{1113} & 261 & \textbf{1144} & 346 & \textbf{1340} \\
$^\uparrow$Percentage$_\%$
& 20.78 & \textbf{79.22} & 18.58 & \textbf{81.42} & 20.52 & \textbf{79.48} \\
\bottomrule
\end{tabular*}%
}
\end{table*}

Tabs.~\ref{tab:user_study_text} and~\ref{tab:user_study_image} show that post-trained outputs are strongly preferred over their pretrained counterparts across all three criteria in both conditioning settings, demonstrating consistent improvements in perceived 3D generation quality.

\section{More Ablation Studies}
\vspace{-0.1cm}
\label{more_ablation}
We conduct additional ablations on three key design choices in our framework: reward model selection, rendering configuration, and view aggregation. For reward model selection, we post-train TIGON~\citep{cen2026textimageconditioned3dgeneration} for 100 epochs. For rendering configuration and view aggregation, we post-train TIGON for 50 epochs and report the final-epoch results. These experiments provide further insights into reward-based post-training for 3D generation. We also examine how post-training affects different 3D representations.

\subsection{Reward Model Selection}
\vspace{-0.1cm}
\begin{table*}[t] \centering \caption{Ablation of reward model selection for text-conditioned TIGON post-training without CFG.} \label{tab:text_reward_model_ablation} \setlength{\tabcolsep}{4pt} \renewcommand{\arraystretch}{0.9} \begin{tabular*}{\textwidth}{ @{\extracolsep{\fill}}lccccccc } \toprule \multirow{2}{*}{Reward Model} & \multicolumn{2}{c}{CLIP $\uparrow$} & \multicolumn{2}{c}{PickScore $\uparrow$} & \multicolumn{2}{c}{HPSv3++ $\uparrow$} & \multirow{2}{*}{Uni3D $\uparrow$} \\ \cmidrule(lr){2-3} \cmidrule(lr){4-5} \cmidrule(lr){6-7} & Max & Mean & Max & Mean & Max & Mean & \\ \midrule 
Base Model & 0.332 & 0.309 & 21.099 & 20.633 & 0.429 & -0.142 & 0.183 \\ \midrule 
PickScore & \textbf{0.349} & \textbf{0.327} & \textbf{21.564} & \textbf{21.133} & 2.223 & 1.158 & 0.189 \\ 
HPSv2.1 & 0.337 & 0.313 & 21.451 & 21.003 & 2.543 & 1.403 & 0.181 \\ 
HPSv3++ & 0.340 & 0.316 & 21.500 & 21.048 & 2.884 & 1.730 & 0.187 \\ 
HPSv3 & \underline{0.342} & \underline{0.319} & \underline{21.520} & \underline{21.116} & \textbf{3.353} & \textbf{2.133} & \textbf{0.193} \\ \bottomrule 
\end{tabular*} 
\end{table*}

\begin{figure}[t]
    \centering
    \includegraphics[width=1.\linewidth]{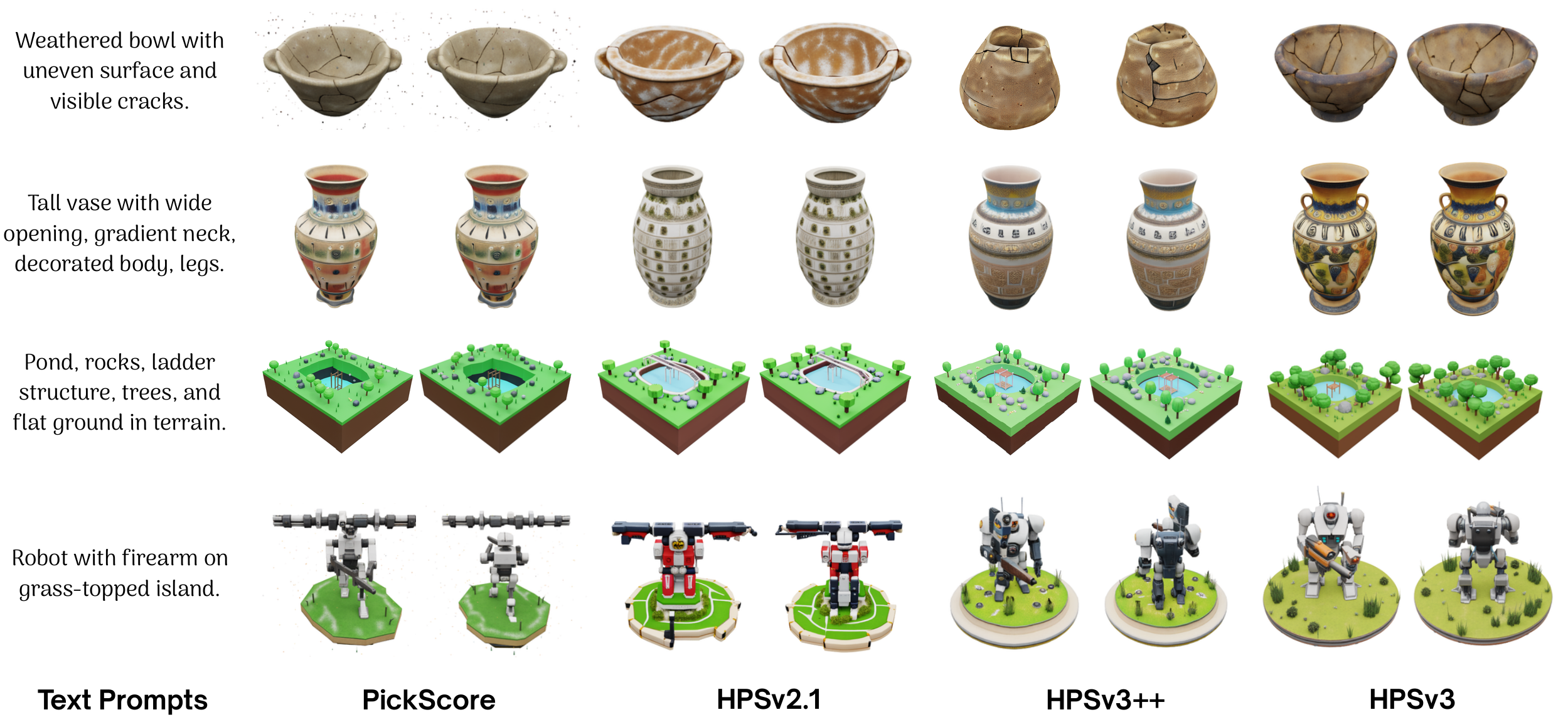}
    \caption{\textbf{Qualitative comparison of Aesthetic Reward model selection for text-to-3D post-training without CFG.} HPSv3 produces more visually detailed and consistent 3D assets than the alternative reward models.}
    \label{fig:aesthetic_model_ablation}
\end{figure}

\begin{table*}[t] \centering \caption{Ablation of similarity models for reference-aligned view selection and Image Alignment Reward in image-conditioned TIGON post-training without CFG.} \label{tab:similarity_model_ablation} \setlength{\tabcolsep}{5pt} \renewcommand{\arraystretch}{0.9} \begin{tabular*}{\textwidth}{ @{\extracolsep{\fill}}lccccc } \toprule Similarity Model & CLIP $\uparrow$ & DreamSim $\uparrow$ & DINOv3 $\uparrow$ & Uni3D $\uparrow$ \\ \midrule
Base Model & 0.871 & 0.857 & 0.854 & 0.242 \\ \midrule
DINOv3 & \underline{0.904} & \underline{0.895} & \textbf{0.904} & \underline{0.254} \\ 
DreamSim & \textbf{0.905} & \textbf{0.898} & \underline{0.901} & \textbf{0.255} \\ \bottomrule 
\end{tabular*} 
\end{table*}

We ablate the choice of Aesthetic Reward model for text-to-3D post-training by comparing PickScore~\citep{pickscore}, HPSv2.1~\citep{wu2023humanpreferencescorev2}, HPSv3++~\citep{hpsv3++}, and HPSv3~\citep{ma2025hpsv3widespectrumhumanpreference}. As shown in Table~\ref{tab:text_reward_model_ablation}, PickScore achieves the highest CLIP and PickScore scores. However, these metrics may favor closely related reward models: PickScore is evaluated by the same model and may also benefit on CLIP because it builds upon CLIP~\citep{clip}. We therefore complement the quantitative results with the qualitative comparison in Fig.~\ref{fig:aesthetic_model_ablation}. HPSv3 produces more visually detailed assets and delivers the strongest overall performance, including the highest HPSv3++ and Uni3D scores. Based on both quantitative and qualitative evidence, we adopt HPSv3 as the default model for the Aesthetic Reward, while retaining compatibility with alternative reward models.

In contrast, we find that model selection for the other reward components, including VLMs, image encoders, and 3D multimodal language models, has a limited impact on final performance. For example, Tab.~\ref{tab:similarity_model_ablation} shows that DreamSim and DINOv3 achieve comparable performance after 50 epochs. We therefore choose the models used in our current setup based primarily on their availability and implementation practicality, while our framework remains compatible with alternative models.

\subsection{Rendering Configuration}
\vspace{-0.1cm}
\begin{table*}[t] \centering \caption{Ablation of rendering setups for text-conditioned TIGON post-training without CFG.} \label{tab:text_rendering_ablation} \setlength{\tabcolsep}{4pt} \renewcommand{\arraystretch}{0.9} \begin{tabular*}{\textwidth}{ @{\extracolsep{\fill}}lccccccc } \toprule \multirow{2}{*}{Rendering Setup} & \multicolumn{2}{c}{CLIP $\uparrow$} & \multicolumn{2}{c}{PickScore $\uparrow$} & \multicolumn{2}{c}{HPSv3++ $\uparrow$} & \multirow{2}{*}{Uni3D $\uparrow$} \\ \cmidrule(lr){2-3} \cmidrule(lr){4-5} \cmidrule(lr){6-7} & Max & Mean & Max & Mean & Max & Mean & \\ \midrule
Base Model & 0.332 & 0.309 & 21.099 & 20.633 & 0.429 & -0.142 & 0.183 \\ \midrule
AR3D-R1 Views & \underline{0.339} & \underline{0.317} & \underline{21.523} & \underline{21.069} & \underline{2.267} & \underline{1.147} & \underline{0.184} \\ 
12 Icosahedron Views (Ours) & \textbf{0.348} & \textbf{0.326} & \textbf{21.592} & \textbf{21.145} & \textbf{2.645} & \textbf{1.432} & \textbf{0.189} \\ \bottomrule
\end{tabular*} 
\end{table*}

\begin{table*} \centering \caption{\textbf{Ablation of camera correction for image-conditioned TIGON post-training without CFG.} Without camera correction, we select the highest-similarity view among 18 renderings.} \label{tab:camera_correction_ablation} \setlength{\tabcolsep}{5pt} \renewcommand{\arraystretch}{0.9} \begin{tabular*}{\textwidth}{ @{\extracolsep{\fill}}lccccc } \toprule Rendering Configuration & CLIP $\uparrow$ & DreamSim $\uparrow$ & DINOv3 $\uparrow$ & Uni3D $\uparrow$ \\ \midrule
Base Model & 0.871 & 0.857 & 0.854  & 0.242 \\ \midrule
w/o Camera Correction & \underline{0.893} & \underline{0.885} & \underline{0.887} & \underline{0.251} \\ 
w/ Camera Correction (Ours) & \textbf{0.905} & \textbf{0.898} & \textbf{0.901} & \textbf{0.255} \\ \bottomrule 
\end{tabular*} 
\end{table*}
We examine how rendering configurations affect reward-based post-training in both text-conditioned and image-conditioned settings. For text-to-3D generation, we study the effect of view coverage, while for image-to-3D generation, we evaluate the importance of camera correction.

For text-conditioned post-training, we compare our 12-view icosahedral setup with the six uniformly spaced orbit views used by AR3D-R1~\citep{tang2025readyrltextto3dgeneration}, keeping the reward design fixed. Table~\ref{tab:text_rendering_ablation} shows that our setup performs better across all metrics, benefiting from broader elevation and azimuth coverage that reduces the risk of missing frontal views under extreme orientations. For image-conditioned post-training, we evaluate our camera correction technique against a variant using the same rendered views and Image Alignment Reward but treating the initially most similar view as the reference-aligned view. Table~\ref{tab:camera_correction_ablation} demonstrates the effectiveness of camera correction.

\subsection{View Aggregation}
\vspace{-0.1cm}
\begin{table*}[!h] \centering \caption{Ablation of view aggregation strategies for text-conditioned TIGON post-training without CFG.} \label{tab:text_view_aggregation_ablation} \setlength{\tabcolsep}{4pt} \renewcommand{\arraystretch}{0.9} \begin{tabular*}{\textwidth}{ @{\extracolsep{\fill}}lccccccc } \toprule \multirow{2}{*}{View Aggregation} & \multicolumn{2}{c}{CLIP $\uparrow$} & \multicolumn{2}{c}{PickScore $\uparrow$} & \multicolumn{2}{c}{HPSv3++ $\uparrow$} & \multirow{2}{*}{Uni3D $\uparrow$} \\ \cmidrule(lr){2-3} \cmidrule(lr){4-5} \cmidrule(lr){6-7} & Max & Mean & Max & Mean & Max & Mean & \\ \midrule 
Base Model & \underline{0.332} & \underline{0.309} & 21.099 & 20.633 & 0.429 & -0.142 & \underline{0.183} \\ \midrule 
Mean & 0.230 & 0.201 & 19.857 & 19.495 & 0.087 & -0.339 & 0.102 \\ 
Max-Mean &  0.328 & 0.306 & \underline{21.319} & \underline{20.895} & \underline{2.319} & \underline{1.264} & 0.176 \\ 
Max & \textbf{0.348} & \textbf{0.326} & \textbf{21.592} & \textbf{21.145} & \textbf{2.645} & \textbf{1.432} & \textbf{0.189} \\ \bottomrule 
\end{tabular*} 
\end{table*}

\begin{figure}[!h]
    \centering
    \includegraphics[width=1.\linewidth]{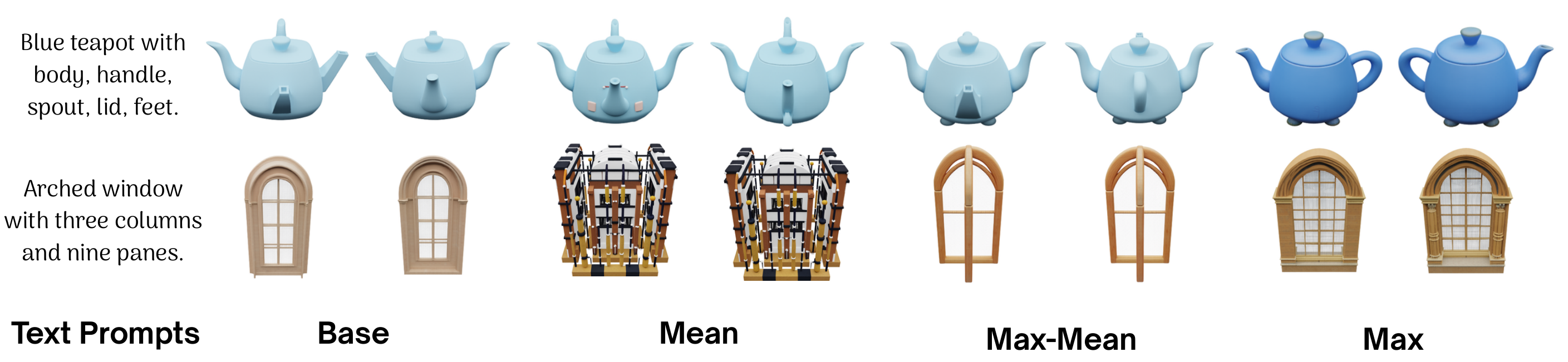}
    \caption{\textbf{Qualitative comparison of view aggregation strategies for text-to-3D post-training without CFG.} Max aggregation mitigates the Janus artifacts induced by mean aggregation.}
    \label{fig:view_aggregation}
\end{figure}

As discussed in Sec.~\ref{text-to-3D-reward}, different views naturally have different reward upper bounds, and averaging rewards across views may encourage reward hacking and Janus artifacts.  We therefore compare mean aggregation, max aggregation, and an alternating Max-Mean strategy that switches between the two across successive epochs. 

As shown in Table~\ref{tab:text_view_aggregation_ablation} and Fig.~\ref{fig:view_aggregation}, mean aggregation substantially degrades performance across all metrics, even relative to the base model. Alternating Max-Mean improves upon the base model but remains consistently inferior to max aggregation, indicating that applying mean aggregation in only half of the epochs still degrades generation quality despite alternating with max aggregation. Max aggregation achieves the best performance across all metrics, supporting our hypothesis that focusing on the most informative view provides a more effective training signal. We therefore adopt max aggregation by default.

\subsection{3D Representations}
\vspace{-0.1cm}
\begin{figure}[!h]
    \centering
    \vspace{-4mm}
    \includegraphics[width=0.9\linewidth]{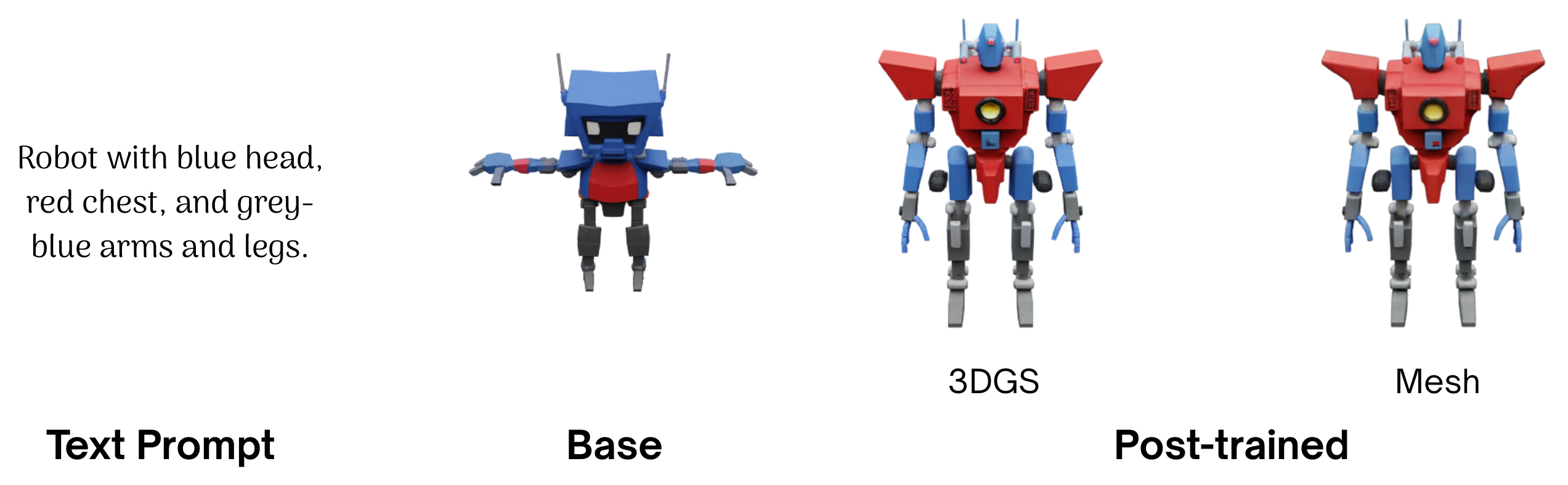}
    \caption{\textbf{Effect of post-training across 3D representations on TIGON.} Models post-trained with the 3DGS decoder retain consistent improvements when evaluated with the mesh decoder.}
    \vspace{-4mm}
    \label{fig:gaussian_vs_mesh}
\end{figure}
We examine how post-training affects different 3D representations in generators equipped with multiple representation-specific decoders, such as TRELLIS~\citep{xiang2025structured3dlatentsscalable} and TIGON~\citep{cen2026textimageconditioned3dgeneration}. As shown in Fig.~\ref{fig:gaussian_vs_mesh}, a generator post-trained using the 3DGS decoder produces visually consistent outputs when evaluated using the mesh decoder. This suggests that post-training improves the shared latent representation rather than overfitting to the representation used for reward computation. Since the decoders remain frozen during post-training, the improvements can transfer across output representations. We can therefore use the representation that enables the most efficient rendering and reward computation.

\section{Limitations and Future Work}
\vspace{-0.1cm}
Despite the strong results, our experiments use a relatively small post-training dataset due to limited computing resources, and we have not yet evaluated scalability to larger prompt sets, such as 20K or 100K prompts. Multi-stage adaptation also introduces considerable computational and memory costs: with a group size of $n$ at each stage, an L-stage rollout tree produces $n^L$ terminal assets, making post-training particularly costly for RL algorithms that require large group sizes and for generators with many stages. Moreover, keeping multiple stages and rollouts in memory may require additional memory management or parameter offloading, potentially increasing training time. Future work could explore larger datasets and more efficient rollout strategies, such as selective branching. Finally, our reward design does not explicitly assess fine geometric details in complex objects or material quality for physically based rendering (PBR), including reflectance, roughness, and lighting-dependent appearance, which we leave for future exploration.

\section{More Qualitative Results}
\begin{figure}
\centering
\includegraphics[width=1.1\linewidth]{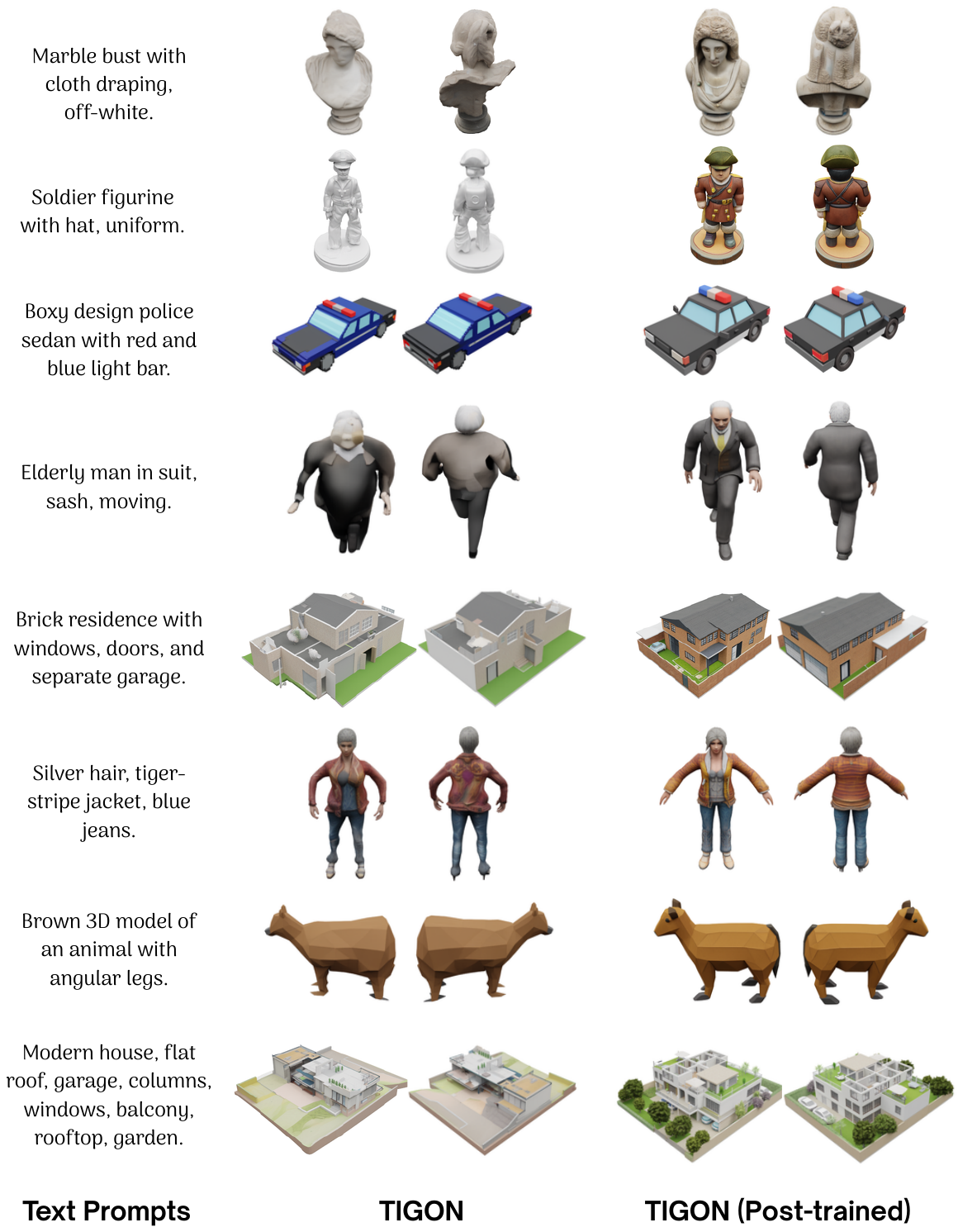}
\caption{Qualitative results of post-trained text-conditioned TIGON without CFG.}
\end{figure}

\begin{figure}
\centering
\includegraphics[width=1.1\linewidth]{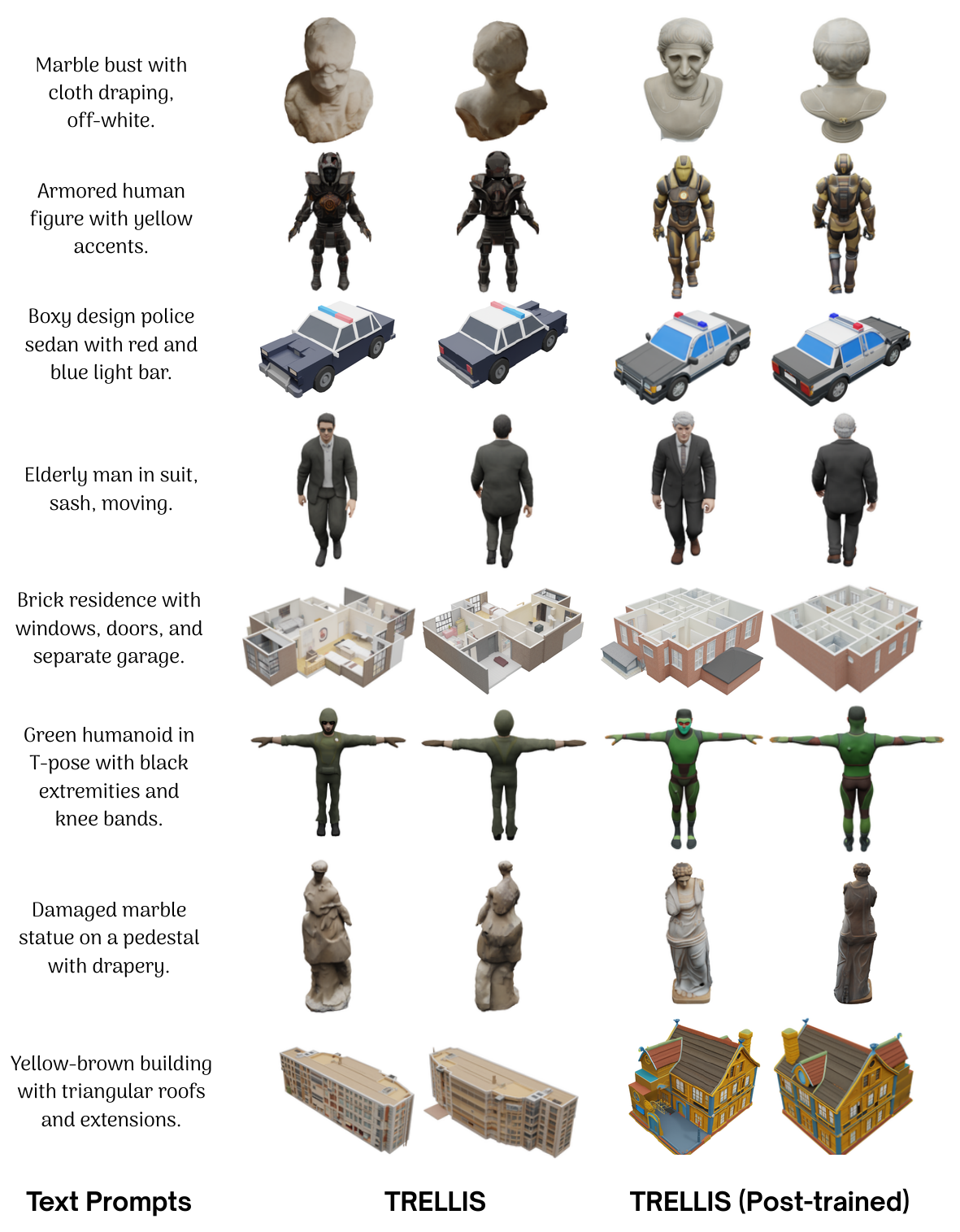}
\caption{Qualitative results of post-trained text-conditioned TRELLIS without CFG.}
\end{figure}

\begin{figure}
\centering
\includegraphics[width=1.1\linewidth]{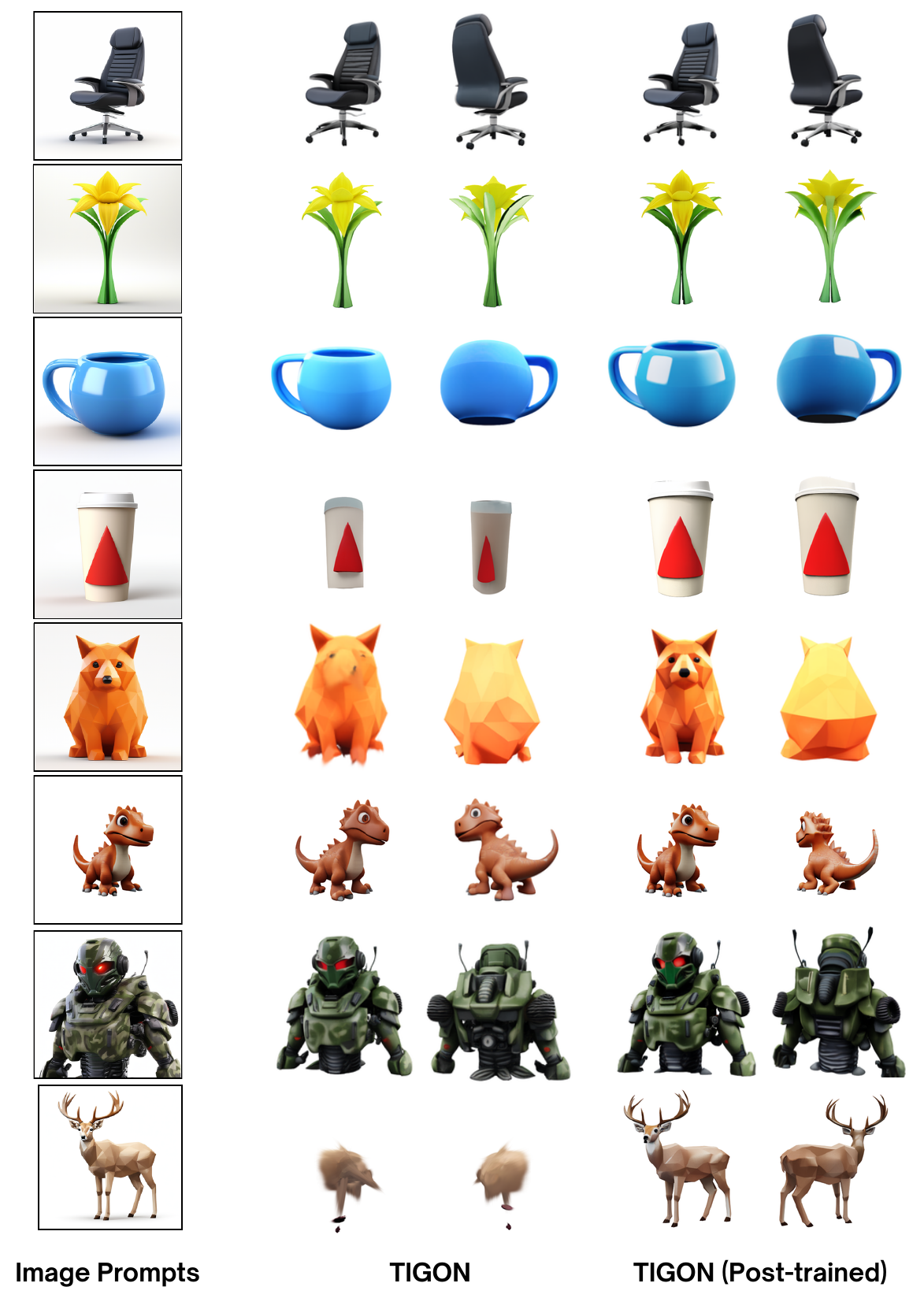}
\caption{Qualitative results of post-trained image-conditioned TIGON without CFG.}
\end{figure}

\begin{figure}
\centering
\includegraphics[width=1.1\linewidth]{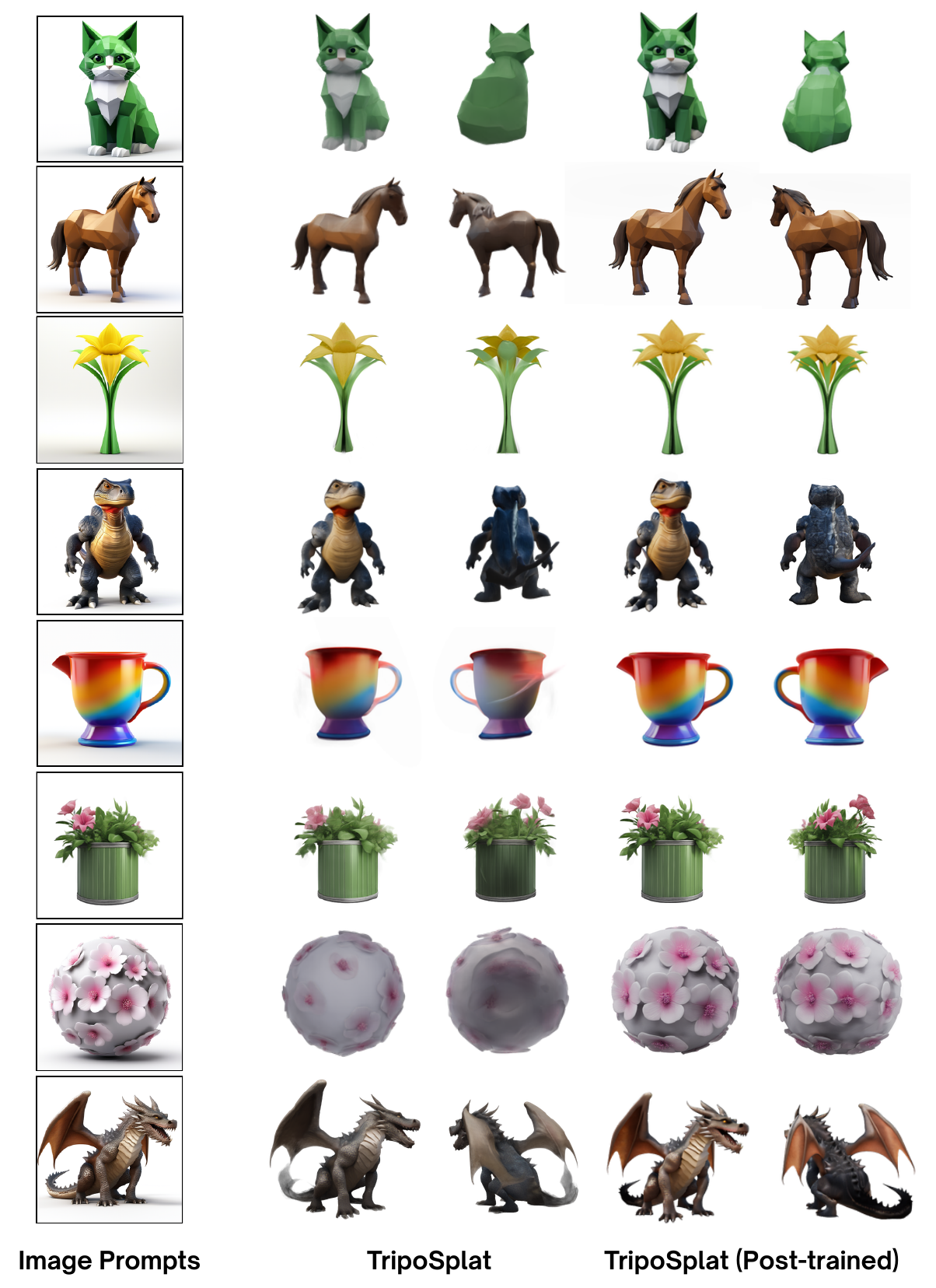}
\caption{Qualitative results of post-trained image-conditioned TripoSplat without CFG.}
\end{figure}

\begin{figure}
\centering
\includegraphics[width=1.1\linewidth]{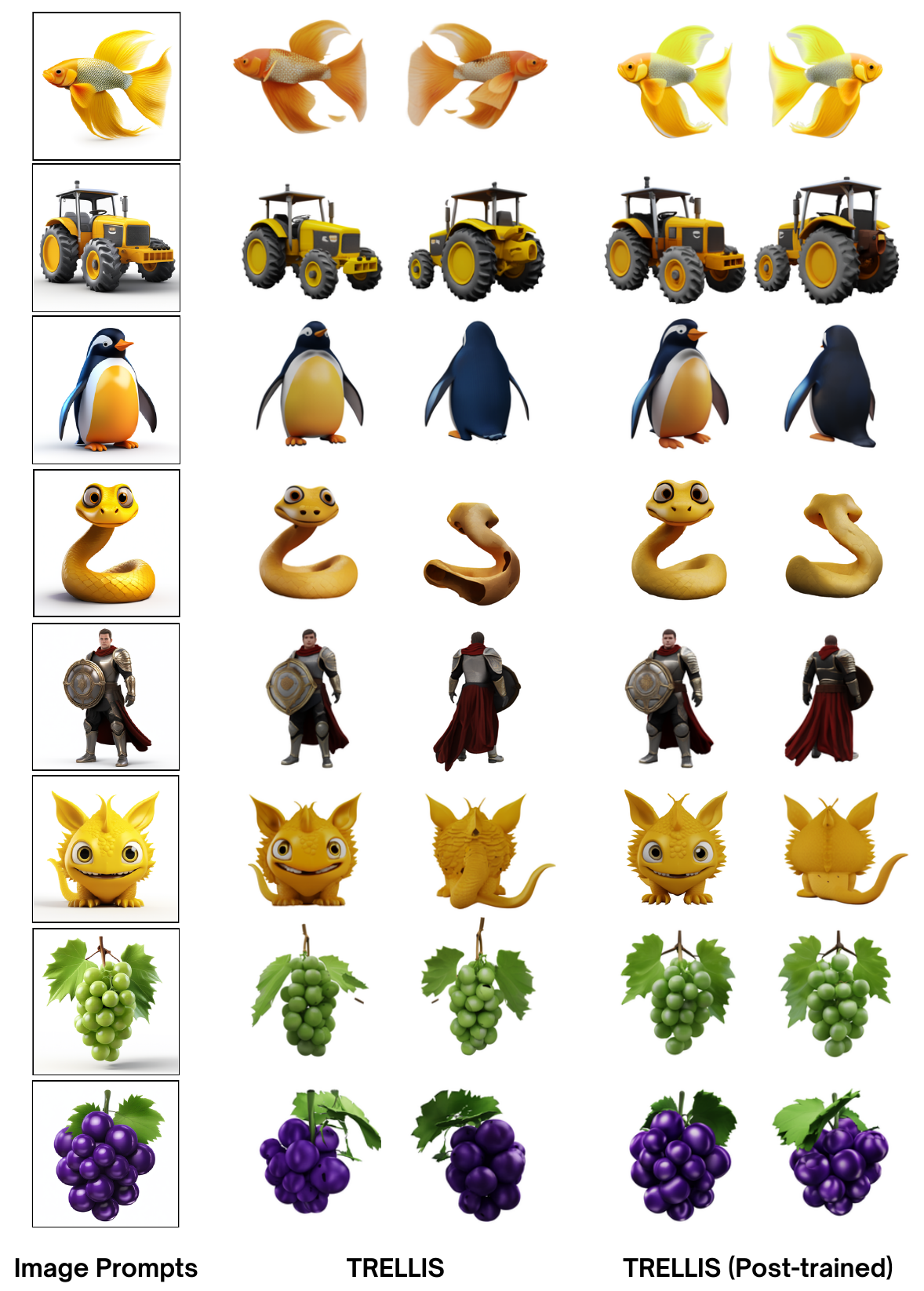}
\caption{Qualitative results of post-trained image-conditioned TRELLIS without CFG.}
\end{figure}

\end{document}